\documentclass[letterpaper]{article} %
\usepackage[ccby]{aaai2027}  %
\usepackage[hyphens]{url}  %
\usepackage{graphicx} %
\usepackage{natbib}  %
\usepackage{caption} %
\usepackage{amsmath}
\usepackage{amssymb}
\usepackage{booktabs}
\usepackage{multirow}
\usepackage{algorithm}
\usepackage{algorithmic}
\usepackage{array}
\usepackage{xcolor}

\newcommand{\method}{{Embodied-AD}}
\newcommand{\ead}{{EAD}}
\newcommand{\ourspsv}{{EAD}$_{\textsc{psv}}$}
\newcommand{\oursact}{{EAD}$_{\textsc{act}}$}
\newcommand{\dataset}{{RoboIAD-40}}

\title{Embodied-AD: Industrial Anomaly Detection through Robotic View Acquisition}
\author{
    Xi Jiang\textsuperscript{\rm 1},
    Zesheng Yang\textsuperscript{\rm 1},
    Bingzhang Hu\textsuperscript{\rm 3}\thanks{Corresponding authors.},
    Feng Zheng\textsuperscript{\rm 1,\rm 2}\footnotemark[1]
}
\affiliations{
    \textsuperscript{\rm 1}Southern University of Science and Technology\\
    \textsuperscript{\rm 2}Spatialtemporal AI\\
    \textsuperscript{\rm 3}Key Laboratory of Atmospheric Optics, Anhui Institute of Optics and Fine Mechanics, HFIPS, Chinese Academy of Sciences\\
    \{jiangx2020, 12231140\}@mail.sustech.edu.cn,
    hubzh@aiofm.ac.cn,
    f.zheng@ieee.org
}

\begin{document}

\maketitle

\begin{abstract}
Industrial anomaly detection is an important component of industrial automation because it can identify defects after learning only from defect-free products.
Most existing methods are nevertheless designed for fixed viewpoints or isolated object scans, which do not reflect how a robot observes products from reachable viewpoints in a cluttered factory scene.
We introduce \dataset{}, a 40-category simulated benchmark in which a 7-DoF manipulator with a controllable wrist-mounted camera observes industrial objects with subtle defects in a conveyor environment.
We further introduce \method{}, a unified framework for passive and active robotic inspection that conditions a 2D feature-reconstruction detector on pose-aligned normal references rendered from 3D Gaussian templates, combining 3D viewpoint consistency with the sensitivity of 2D features to subtle appearance defects.
Its passive mode aggregates anomaly evidence across acquired views, while its active mode reuses the same perception stack and additionally selects reachable views through coverage-aware control, pose-conditioned score calibration, and evidence-guided refinement.
The passive mode achieves the strongest average performance on four established multi-view benchmarks and leads all evaluated metrics on \dataset{}, including 0.899 object AUROC and 0.530 pixel AP, while the active mode reaches 0.919 object AUROC using roughly one third as many views.
\end{abstract}

\section{Introduction}

Industrial anomaly detection (IAD) trains only on normal, defect-free samples~\citep{bergmann2019mvtec,jiang2026iadsurvey}.
It can therefore be deployed to new products without collecting defect libraries, which makes it suitable for flexible robot-assisted inspection.
Most IAD methods, however, are developed in fixed, purpose-built imaging environments~\citep{jiang2026iadsurvey,jiang2026adcopilot} rather than for observations acquired by a moving robot.

\begin{figure*}[t]
\centering
\includegraphics[width=0.98\textwidth]{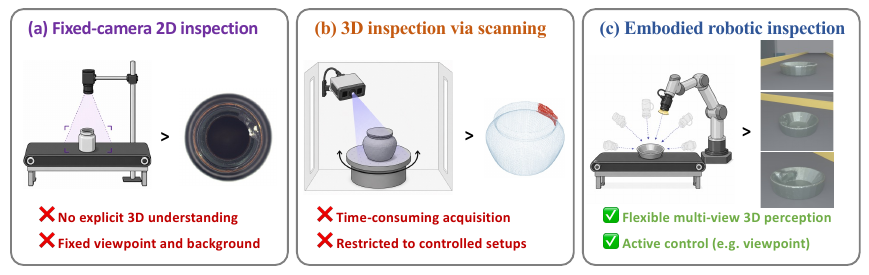}
\vspace{-0.8em}
\caption{Two existing regimes for acquiring inspection images, and the embodied regime studied in this work.} 
\vspace{-0.2em}
\label{fig:teaser}
\end{figure*}

Existing IAD resources fall into two classes (Figure~\ref{fig:teaser}).
The first class is captured by fixed cameras, such as MVTec AD~\citep{bergmann2019mvtec}, VisA~\citep{zou2022visa}, and Real-IAD~\citep{wang2024realiad}.
These datasets keep backgrounds and viewpoints stable, and performance can degrade when viewpoint and illumination vary~\citep{cao2025m2ad}.
They also provide no explicit 3D object model.
The second class is captured by 3D scanners or orbiting cameras around the object, such as Real3D-AD~\citep{liu2023real3dad}, MAD~\citep{zhou2023pad}, and RAD~\citep{zhou2024rad}.
These datasets typically use isolated objects or simplified backgrounds.
Their 3D scanning or dense orbital capture also differs from online inspection in an industrial scene.
A wrist-mounted camera can instead observe an object from reachable viewpoints and adapt subsequent views to acquired evidence.

To realize this vision under controlled and reproducible conditions, we construct \dataset{}, a simulated inspection benchmark built on an embodied-AI simulation platform.
The environment contains a factory conveyor scene and a 7-DoF Franka Panda manipulator with a wrist-mounted camera and its own light source.
The simulator models gravity, collision, and realistic lighting.
Starting from Anomaly-ShapeNet 3D meshes~\citep{li2024anomalyshapenet}, we attach a set of physically based materials to build industrial objects carrying tiny defects.
Unlike same-instance protocols, each category provides multiple normal training instances and multiple test instances for every defect type.
The benchmark offers an offline and an online mode.
The offline mode aligns with existing multi-view IAD protocols.
For each object, the manipulator captures 48 dispersed views selected by farthest-point sampling over the reachable dome and provides all of them to the detector.
The benchmark contains 1{,}352 object instances and 64{,}896 images, while its defects remain sub-percent in image area.
The online mode instead lets the detector interact with the environment, so detection and camera control run in a closed loop, in the spirit of active perception~\citep{bajcsy2018revisiting}.
Camera pose, lighting, and view range expose control interfaces.
An algorithm can use current observations to steer these controls, e.g., re-examining a suspicious region from a nearby angle.

To address both benchmark modes, we introduce \method{} (\ead{}), a unified framework that combines pose-aligned normal rendering from 3D Gaussian templates with 2D feature reconstruction.
Its passive and active modes, denoted \ourspsv{} and \oursact{}, share this perception stack but differ in whether views are given or selected online.
Existing 3D anomaly detection methods concentrate on geometric modeling and compare the shape of the test object against normal references.
They can miss defects that barely alter geometry, such as shallow scratches.
The 3D renderings encode object shape and query pose, while the 2D features retain sensitivity to small appearance changes.
Through conditioned training, \ourspsv{} couples five components, namely object grounding, Gaussian template modeling, viewpoint registration, render-conditioned reconstruction, and cross-view evidence fusion.
During reconstruction, the query consults a normal reference rendered from the same viewpoint.
Deviations from the pose-matched normal features form the anomaly residual.
The active mode, \oursact{}, works in the online setting and additionally decides where to look and how many views to spend.
From normal assets alone, it builds a reachable coverage prior and estimates the statistics used for pose-conditioned score calibration.
At test time, a stateful controller selects the next low-travel coverage action from the current pose and tracks calibrated scores of acquired views.
After coverage, it acquires up to two continuous views around the most suspicious pose before deciding.
It uses no learned policy and never consults unacquired views.

On \dataset{}, \ourspsv{} establishes a leading baseline, achieving 0.899 object AUROC, while \oursact{} reaches 0.919.
On four other multi-view benchmarks, \ourspsv{} also attains the highest macro-average performance.
Our dataset, code, and interactive IAD simulator are available at \url{https://jam-cc.github.io/Embodied-AD/}.

\begin{figure*}[t]
\centering
\includegraphics[width=0.97\textwidth]{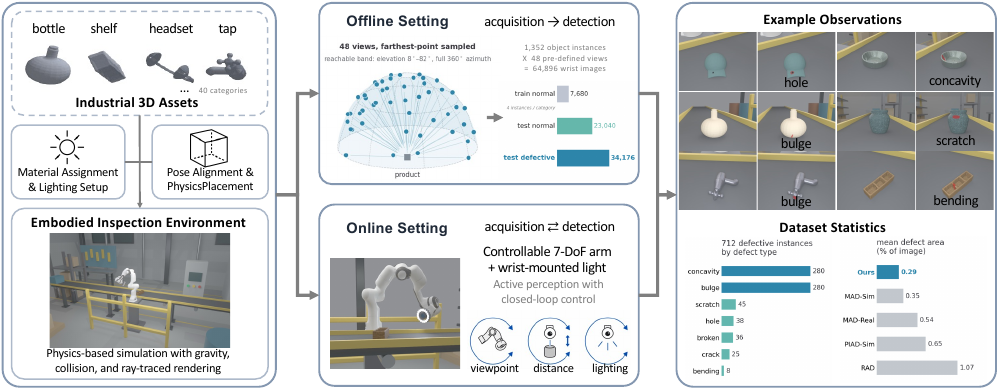}
\vspace{-0.8em}
\caption{Construction of \dataset{} and its offline and online acquisition modes.}
\vspace{-1.1em}
\label{fig:dataset}
\end{figure*}

\section{Related Work}

\paragraph{Fixed-view industrial anomaly detection.}
Fixed-view IAD treats image acquisition as given, with normal training images and test observations captured from predefined cameras.
MVTec AD~\citep{bergmann2019mvtec} established normal-only detection with pixel-level annotations, and VisA~\citep{zou2022visa} broadened its evaluation to more diverse industrial objects~\citep{jiang2025mmad}.
Real-IAD~\citep{wang2024realiad} and MANTA~\citep{fan2025manta} extend each object to five views, but these views are still supplied by a fixed camera rig with a stable background without making viewpoint acquisition part of the inspection task.
Within this setting, recent detectors often use frozen self-supervised image features~\citep{oquab2023dinov2} and reconstruction decoders~\citep{guo2025dinomaly} to model normal appearance.

\paragraph{Object-centric 3D and pre-collected multi-view inspection.}
Object-centric 3D benchmarks provide complete geometry: Real3D-AD~\citep{liu2023real3dad} scans isolated objects, Anomaly-ShapeNet~\citep{li2024anomalyshapenet} synthesizes 3D defects across 40 categories, and SiM3D~\citep{costanzino2025sim3d} combines multiview images, point clouds, and CAD models.
Pre-collected multi-view benchmarks instead supply image sets around each object: MAD/PAD~\citep{zhou2023pad} and PIAD~\citep{yang2025piad} vary test pose on orbital captures, RAD~\citep{zhou2024rad} captures 50+ robot-held views, M2AD~\citep{cao2025m2ad} crosses views with illuminations, and MMVIAD~\citep{zhao2026mmviad} records video sweeps.
On these inputs, OmniposeAD~\citep{zhou2023pad} and Looking 3D~\citep{bhunia2024looking3d} align queries to 3D references; Multi-Flow exchanges neighbor-view features~\citep{kruse2025multiflow}; SplatPose, IGSPAD, SplatPose+, and RPE-PAD estimate pose via 3D Gaussian Splatting (3DGS) optimization, feature matching, or relative pose learning~\citep{kruse2024splatpose,jiang2024igspad,liu2024splatposeplus,zhang2026rpepad}; PTAD handles texture-free 3D references~\citep{zhuo2026ptad}; and Marchi et al.\ adapt to cluttered backgrounds via foreground extraction~\citep{marchi2026realistic}.
Across these methods, acquisition remains separated from inference, and none decides which view to acquire next.

\paragraph{Active vision and active inspection.}
Next-best-view selection maximizes reconstruction or information objectives for radiance fields and mapping~\citep{jiang2023fisherrf,li2024activesplat}.
These objectives measure geometric completeness rather than sub-percent defect visibility.
AVATAR~\citep{liu2026avatar} inspects against a CAD digital twin but executes a pre-computed, fixed viewpoint set with no evidence-driven selection or budget.
PiCo~\citep{yan2026pico} actively reorients the object to canonicalize its pose rather than selecting informative views.
Robotic inspection of large components pairs a manually predefined camera plan with tactile follow-up~\citep{agarwal2023robotic}, so the camera views themselves never respond to anomaly evidence.
Among these methods, none selects the next view from the anomaly evidence of the same test instance under explicit view and motion budgets.

\section{Benchmark: RoboIAD-40}

\dataset{} is built on SAPIEN~\citep{xiang2020sapien}, which integrates gravity simulation, robot control, and ray-traced rendering.
Using one engine keeps the object physics and wrist-camera images consistent.
The cell is a procedurally built conveyor station with rails, guards, and background structures.
A 7-DoF Franka Panda beside the belt carries an RGB camera and a co-moving light at its wrist.
We highlight the design choices that a working inspection cell requires but that 3D anomaly assets do not provide.

\paragraph{Placing objects under physical constraints.}
Anomaly-ShapeNet meshes~\citep{li2024anomalyshapenet} do not share a consistent up-axis.
For many meshes, the semantically upright pose is not physically stable, so naive placement leaves rounded-base objects perched on an edge.
We first recover each mesh's opening direction as the area-weighted outward normal of the convex-hull faces that cap its largest cavity.
We then let the object settle under gravity into the stable resting pose whose recovered up-axis stays closest to vertical.
This yields stable belt contact across categories, with a few irregular meshes documented at their best stable pose.
Lighting uses a soft multi-area-light rig that is identical for training and test.
Because the products include metallic surfaces, the wrist light is an area source rather than a spotlight, which the ray tracer would under-sample.
The camera-mounted area source produces specular highlights that reveal fine surface relief.

\paragraph{Materials, defects, and perturbation.}
We attach per-category physically based materials spanning metal, plastic, rubber, fabric, wood, marble, and painted finishes, with no train/test shift within a category.
The 40 categories carry seven defect types across 1{,}352 object instances and 64{,}896 wrist images.
Every test instance is perturbed by a deterministic, seeded placement jitter of up to 2\,cm in translation and $10^\circ$ in yaw about the vertical axis.
Because the arm poses are fixed while the object shifts and rotates beneath them, this jitter prevents the exact pixel alignment available in same-instance benchmarks.
It also approximates placement variation across repeated product arrivals.

\paragraph{Reachable viewpoints and coverage.}
Candidate directions are sampled as an equal-solid-angle Fibonacci dome (elevation $8^\circ$ to $82^\circ$).
Each candidate is admitted only if it is inverse-kinematics reachable, unoccluded, collision-free for the whole arm, and connected to a collision-free home-to-view path.
Farthest-point sampling over the admitted directions then selects 48 dispersed views, so coverage is as uniform as reachability allows rather than clustered.
A category is rendered only if at least 36 clean reachable views survive.
Anomaly masks are produced by rendering the defect surface as a separate segmentation actor.
The resulting mask is occlusion-aware: an empty mask means the defect is not visible from that pose rather than that rendering failed.
A defect is visible in 74.96\% of the 34{,}176 anomaly-mask frames, with a median visible area of 0.165\% of the image.
These cases quantify the limited defect visibility available within the fixed view menu.

\begin{figure*}[t]
\centering
\includegraphics[width=0.97\textwidth]{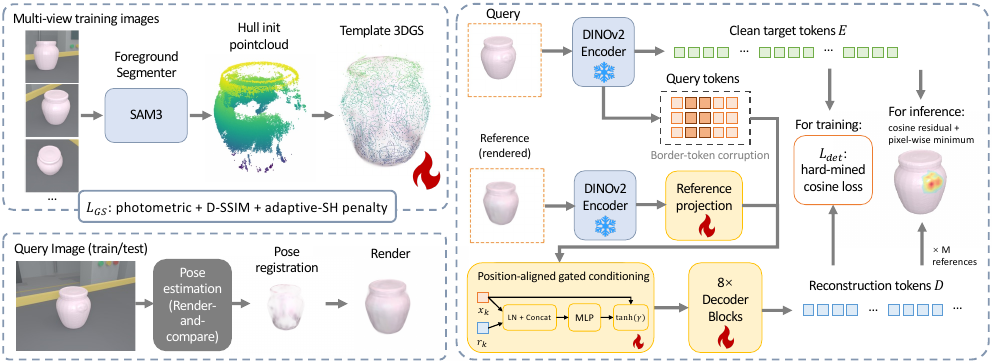}
\vspace{-0.8em}
\caption{The shared perception stack in its passive-mode roles. Left: normal templates become renderable Gaussian models, so a normal reference can be produced at any query's exact viewpoint. Right: conditioned on that same-pose reference, the decoder reconstructs what the viewpoint \emph{should} contain, and the query's deviation from this reconstruction exposes defects.}
\label{fig:perception}
\vspace{-1.1em}
\end{figure*}

\paragraph{Protocol and metrics.}
We report the standard anomaly-detection metrics, image and pixel AUROC and AP, so results are directly comparable to prior benchmarks.
Two design choices differ from them.
First, evaluation is object-level as well as image-level.
Because a defect may be visible from only a subset of viewpoints, object-level evaluation better reflects the final inspection decision over a physical instance.
On \dataset{}, image labels follow defect visibility: a view is anomalous only when its occlusion-aware ground-truth defect mask is nonempty, whereas the object label follows the physical instance.
Second, training provides several normal template instances per category rather than a single normal set.
The test instances are different physical objects of the same category, so evaluation is cross-instance.
After $t$ actions, the online system receives only the ordered acquisition history
\begin{equation}
\mathcal H_t=\left\langle(v_i,\theta_i,I_{v_i})\right\rangle_{i=1}^{t},
\end{equation}
where $v_i$ is the commanded viewpoint, $\theta_i$ is the executed robot state returned by the environment, and $I_{v_i}$ is the captured image.
No unacquired view may inform perception, fusion, calibration, or action selection.
The next camera action must lie in the reachable set.
An action selects any reachable continuous camera pose rather than the fixed 48-view menu. Distance and lighting controls are also available, although our current method does not use them.

\section{Method: Embodied-AD}

\ead{} runs in a passive and an active mode that share one perception stack, shown in Figure~\ref{fig:perception}.
We first describe the construction and training of the shared perception stack and then the active controller.

\subsection{Passive Mode: Reference-Conditioned Detection}

\paragraph{Renderable normal references.}
To produce a normal reference at the query viewpoint, we turn each category's $M{=}4$ normal instances into renderable 3D models.
Every training view is segmented by a class-agnostic segmenter~\citep{carion2025sam3} and composited on a white canvas before the subsequent image-based stages.
With calibrated capture poses, grid points that project inside the object mask in nearly all views form a silhouette-carved visual hull without relying on texture correspondences or monocular depth.
The resulting point cloud initializes 3DGS~\citep{kerbl2023gaussian} under
\begin{equation}
\mathcal{L}_{\text{GS}}=(1-\lambda)\lVert \hat{I}-I\rVert_1+\lambda\,\mathcal{L}_{\text{D-SSIM}}+\beta\lVert \mathbf{c}_{\ell\geq1}\rVert_1 ,
\end{equation}
Here $I$ is a training image, $\hat I$ its render, and $\mathcal{L}_{\text{D-SSIM}}=1-\mathrm{SSIM}(I,\hat I)$.
The vector $\mathbf{c}_{\ell\geq1}$ contains the color coefficients of spherical-harmonics degree $\ell\geq1$, i.e.\ the view-dependent part of the color model.
The penalty suppresses unnecessary view-dependent coefficients for matte products while retaining the coefficients required by the photometric loss on glossy products.
Passive registration combines view retrieval, multi-view consistency, and differentiable render-and-compare refinement.
Every template is then rendered at the estimated pose.
One shared rectangle, defined by the union of the template-render boxes, crops the query and references identically.
This operation magnifies the object while keeping all maps in a common frame.

\paragraph{Position-aligned reference conditioning.}
Following feature-reconstruction anomaly detection~\citep{guo2025dinomaly}, a frozen DINOv2 encoder~\citep{oquab2023dinov2} defines the target features.
A decoder behind a narrow noisy bottleneck reconstructs these features, and the encoder--decoder residual forms the anomaly evidence.
An unconditional decoder has no explicit cue about what a location should contain.
For a dent or missing piece, it may reproduce the observed structure and produce a small residual. Reference conditioning instead supplies the expected normal content at each location. Prior reference-based methods compare via a fixed difference of aligned features~\citep{zhou2023pad,huang2022regad} or without same-position correspondence~\citep{bhunia2024looking3d,guo2023thfr}; we instead inject the pose-aligned render inside the decoder via a learned, gated same-position update that preserves spatial identity and regulates the reference contribution.
We inject the reference by \emph{position} rather than content attention: it shares the query's token grid, and each decoder token $x_k$ fuses with reference token $r_k$ at the same position,
\begin{equation}
x_k \leftarrow x_k + \tanh(\gamma)\,\mathrm{MLP}\!\left(\left[\mathrm{LN}(x_k);\,\mathrm{LN}(r_k)\right]\right),
\end{equation}
with a learnable gate $\gamma$ initialized open.
Global cross-attention does not preserve this one-to-one spatial relation because it aggregates reference content across locations.

\paragraph{Reference-conditioned training.}
For each of two encoder target groups, let $e_g$ and $d_g$ be the flattened clean target and decoder output; the training loss is
\begin{equation}
\mathcal{L}_{\text{det}}=\tfrac12\sum_{g=1}^{2}\left(1-\cos(e_g,d_g)\right).
\end{equation}
Within each group, decoder gradients below the top-$10\%$ spatial cosine residuals are scaled by $0.1$ so easy background tokens do not dominate.
The loss is minimized over normal images only and updates the bottleneck, reference projection, and decoder.
With probability $0.9$, a contiguous $20\%$--$50\%$ square of query tokens is replaced by same-image border tokens to imitate missing-part transitions and sharpen localization, while clean encoder features remain the targets.
Dropping the reference with probability $0.2$ retains an unconditional fallback.
A query is paired with a reference rendered at the same pose but usually from a \emph{different} instance, exposing the detector to cross-instance variation at test time.

\paragraph{Passive inference.}
Each image $I$, acquired from one view in a pre-collected bundle $\mathcal{O}$, is registered,
cropped with the shared rectangle, and scored against the $M$ template renders $R^m$; the anomaly
map, image score, and object score are
\begin{align}
A^m &= 1-\cos\!\left(E(I),\,D(I,R^m)\right), \quad A=\min_{m} A^m,\\
s_I &= \operatorname{mean}\nolimits_{\text{top-}1\%} A, \qquad
S_{\mathcal{O}} = \operatorname{mean}_{I\in\operatorname{Top}_3(\mathcal{O})} s_I.
\end{align}
The two aggregations serve complementary roles.
The template minimum reduces sensitivity to instance-specific shape variation, while averaging the top three view scores preserves multi-view evidence and suppresses isolated spikes.

\subsection{Active Mode: Acquisition as a Decision Process}

\oursact{} integrates acquisition and detection in a sequential controller.  Here $v$ denotes a camera viewpoint, a reachable
robot--camera pose around the object; $I_v$ is the captured image, and $d(v,u)$ is the
joint-space angular travel between two viewpoints, evaluated from their robot states.  We
describe one category and omit its index.  The controller maintains its current view, acquired
history $\mathcal H=\mathcal H_t$ (with $t$ omitted below), unvisited coverage views, and remaining refinement budget; $v_0$ is the
robot's default start view.

\paragraph{Normal-derived control priors.}
Let $\mathcal V_{\rm reach}$ be the reachable candidate views, and $\operatorname{Vis}_v$ the template Gaussian centers visible from $v$ under crop and rendered-depth tests. Greedy set cover constructs
\begin{equation}
\mathcal V_{\rm cover}=
\operatorname{GreedyCover}
\left(\mathcal V_{\rm reach},\{\operatorname{Vis}_v\}_{v\in\mathcal V_{\rm reach}};\rho\right),
\end{equation}
to cover fraction $\rho$ of reachable anchors.
Hence self-occluded categories retain more views, while $\mathcal V_{\rm cover}$ constrains exploration without fixing execution order.
Leave-one-template-out normal scoring estimates the view-specific mean $\mu_v$ and deviation $\sigma_v$ for pose-conditioned calibration.

\paragraph{Online coverage and evidence update.}
At a selected view $v$, active inference obtains the camera pose directly from the commanded
robot state, whereas passive inference must estimate it from the acquired images.  The
remaining perception stack is shared:
\begin{equation}
\bigl(A_v,s_v,W_v\bigr)
=\operatorname{Perceive}\!\left(I_v,v;\mathcal G\right),
\end{equation}
where $\mathcal G$ is the set of normal 3DGS templates.  $\operatorname{Perceive}$ comprises
grounding, same-pose rendering, shared-box canonicalization, conditioned reconstruction, and
template-min fusion; it returns the 2D anomaly map $A_v$, raw score $s_v$, and crop transform
$W_v$.  The controller calibrates the score as
\begin{equation}
z_v=\frac{s_v-\mu_v}{\max(\sigma_v,\sigma_0)}.
\end{equation}
This pose-conditioned score calibration compensates for view-dependent shifts in raw detector scores.
In Algorithm~\ref{alg:active}, $\operatorname{Observe}(v)$ performs this update and caches $(A_v,z_v,W_v)$.

\paragraph{Evidence-Guided Refinement and Readout.}
Let $\operatorname{Best}(\mathcal H)$ return the acquired view with largest $z_v$, and let
$\Delta=(\delta_1,\ldots,\delta_L)$ list refinement offsets from smallest to largest.
Algorithm~\ref{alg:active} centers refinement on the suspect view
$v_{\rm sus}=\operatorname{Best}(\mathcal H)$ and tries both sides, collecting
refinement views $\mathcal V_{\rm ref}$ up to budget $B$.  Each accepted view uses the same $\operatorname{Observe}$
update; only its proposal changes.  $\operatorname{FirstFeasible}$ takes the first robot-reachable
candidate in the ordered offsets $\Delta$.
For local verification against transient single-view false positives, we replace the calibrated score $z_{v_{\rm sus}}$ with the neighborhood median over $\{v_{\rm sus}\}\cup\mathcal V_{\rm ref}$ before readout:
\begin{equation}
\begin{aligned}
\tilde z_{v_{\rm sus}}&=\operatorname{median}\!\left(\{z_{v_{\rm sus}}\}\cup\{z_v:v\in\mathcal V_{\rm ref}\}\right),\\
S&=\max_{v\in\mathcal V_{\rm cover}}\tilde z_v,\qquad v_{\rm out}=\operatorname{Best}(\mathcal H),\\
A_{\rm out}&=\operatorname{Unwarp}\!\left(A_{v_{\rm out}},W_{v_{\rm out}}\right),
\end{aligned}
\end{equation}
with $\tilde z_v=z_v$ for $v\neq v_{\rm sus}$. We return the 2D anomaly map from the highest-scoring view; prebuilt normal templates supply coverage and same-pose rendering without reconstructing each test object.  Missing cached nulls at
fallback views are computed from normal templates on demand.
We set $\rho=0.97$, $\delta_1=12^\circ$, $B=2$, and $\sigma_0=0.005$.

\begin{algorithm}[t]
\caption{\oursact{} active inference}
\label{alg:active}
\footnotesize
\begin{algorithmic}[1]
\REQUIRE $\mathcal V_{\rm cover}$, normal templates $\mathcal G$, offsets $\Delta$, budget $B$
\STATE $\mathcal H\leftarrow\varnothing,\ \mathcal V_{\rm todo}\leftarrow\mathcal V_{\rm cover},\
v\leftarrow v_0$
\WHILE{$\mathcal V_{\rm todo}\neq\varnothing$}
  \STATE $v\leftarrow\arg\min_{u\in\mathcal V_{\rm todo}}d(v,u)$
  \STATE append $\operatorname{Observe}(v)$ to $\mathcal H$
  \STATE $\mathcal V_{\rm todo}\leftarrow\mathcal V_{\rm todo}\setminus\{v\}$
\ENDWHILE
\STATE $v_{\rm sus}\leftarrow\operatorname{Best}(\mathcal H),\ \mathcal V_{\rm ref}\leftarrow\varnothing$
\FOR{$\text{side}\in\{-1,+1\}$}
  \IF{$B=0$}
    \STATE \textbf{break}
  \ENDIF
  \STATE $v\leftarrow\operatorname{FirstFeasible}
  (\operatorname{Refine}(v_{\rm sus},\text{side},\Delta))$
  \IF{$v$ exists}
    \STATE append $\operatorname{Observe}(v)$ to $\mathcal H$;\ $\mathcal V_{\rm ref}\leftarrow\mathcal V_{\rm ref}\cup\{v\}$;\ $B\leftarrow B-1$
  \ENDIF
\ENDFOR
\STATE $\tilde z_v\leftarrow z_v$ ($\forall v{\in}\mathcal V_{\rm cover}$);\ $\mathcal Z_{\rm loc}\leftarrow\{z_{v_{\rm sus}}\}\cup\{z_v:v{\in}\mathcal V_{\rm ref}\}$
\STATE $\tilde z_{v_{\rm sus}}\leftarrow\operatorname{median}(\mathcal Z_{\rm loc})$;\ $S\leftarrow \max_{v\in\mathcal V_{\rm cover}}\tilde z_v$
\STATE $v_{\rm out}\leftarrow\operatorname{Best}(\mathcal H)$;\ $A_{\rm out}\leftarrow\operatorname{Unwarp}(A_{v_{\rm out}},W_{v_{\rm out}})$
\RETURN $S,A_{\rm out}$
\end{algorithmic}
\end{algorithm}

\begin{table*}[t]
\centering
\begin{minipage}[t]{0.60\textwidth}
\centering
\scriptsize
\setlength{\tabcolsep}{2.2pt}
\resizebox{\linewidth}{!}{%
\begin{tabular}{lcccccccccc}
\toprule
\multirow{2}{*}{Method} & \multicolumn{2}{c}{MAD-Sim} & \multicolumn{2}{c}{MAD-Real} & \multicolumn{2}{c}{RAD} & \multicolumn{2}{c}{PIAD-Sim} & \multicolumn{2}{c}{Average} \\
\cmidrule(lr){2-3}\cmidrule(lr){4-5}\cmidrule(lr){6-7}\cmidrule(lr){8-9}\cmidrule(lr){10-11}
& \shortstack{Img.\\AUROC} & \shortstack{Pix.\\AP}
& \shortstack{Img.\\AUROC} & \shortstack{Pix.\\AP}
& \shortstack{Img.\\AUROC} & \shortstack{Pix.\\AP}
& \shortstack{Img.\\AUROC} & \shortstack{Pix.\\AP}
& \shortstack{Img.\\AUROC} & \shortstack{Pix.\\AP} \\
\midrule
SplatPose & 0.940 & 0.571 & 0.506 & 0.058 & 0.531 & 0.183 & 0.857 & 0.308 & 0.708 & 0.280 \\
SplatPose+ & 0.964 & \textbf{0.630} & \underline{0.788} & \underline{0.282} & 0.803 & 0.235 & 0.819 & 0.258 & \underline{0.844} & \underline{0.351} \\
PIAD & \textbf{0.972} & 0.507 & 0.643 & 0.099 & 0.637 & 0.292 & 0.936 & \textbf{0.369} & 0.797 & 0.317 \\
PatchCore & 0.772 & 0.172 & 0.622 & 0.189 & 0.770 & 0.315 & \underline{0.941} & 0.265 & 0.776 & 0.235 \\
UniNet & 0.685 & 0.088 & 0.596 & 0.225 & 0.759 & 0.373 & 0.905 & \underline{0.359} & 0.736 & 0.261 \\
Dinomaly2 & 0.652 & 0.098 & 0.713 & 0.259 & \underline{0.924} & \underline{0.560} & 0.853 & 0.323 & 0.786 & 0.310 \\
\ourspsv{} & \underline{0.969} & \underline{0.613} & \textbf{0.838} & \textbf{0.384} & \textbf{0.954} & \textbf{0.563} & \textbf{0.956} & 0.352 & \textbf{0.929} & \textbf{0.478} \\
\bottomrule
\end{tabular}}
\vspace{-0.8em}
\caption{Multi-view anomaly detection on four public benchmarks (best in bold, second best underlined).}
\label{tab:passive}
\vspace{-1em}
\end{minipage}\hfill
\begin{minipage}[t]{0.39\textwidth}
\centering
\scriptsize
\setlength{\tabcolsep}{2.2pt}
\resizebox{\linewidth}{!}{%
\begin{tabular}{lcccccc}
\toprule
Method & \shortstack{Obj.\\AUROC} & \shortstack{Obj.\\AP}
& \shortstack{Img.\\AUROC} & \shortstack{Img.\\AP}
& \shortstack{Pix.\\AUROC} & \shortstack{Pix.\\AP} \\
\midrule
SplatPose$^\dagger$ & 0.517 & 0.647 & 0.521 & 0.459 & 0.935 & 0.016 \\
SplatPose+$^\dagger$ & 0.509 & 0.640 & 0.506 & 0.450 & 0.793 & 0.004 \\
SplatPose+ & 0.527 & 0.660 & 0.691 & 0.588 & 0.974 & 0.072 \\
PIAD$^\dagger$ & 0.492 & 0.632 & 0.544 & 0.473 & 0.953 & 0.023 \\
PIAD & 0.562 & 0.688 & 0.627 & 0.544 & 0.975 & 0.061 \\
PatchCore & 0.754 & 0.827 & 0.700 & 0.665 & 0.979 & 0.180 \\
UniNet & 0.613 & 0.723 & 0.595 & 0.536 & 0.970 & 0.101 \\
Dinomaly2 & \underline{0.850} & \underline{0.908} & \underline{0.794} & \underline{0.771} & \underline{0.992} & \underline{0.461} \\
\ourspsv{} & \textbf{0.899} & \textbf{0.936} & \textbf{0.837} & \textbf{0.823} & \textbf{0.995} & \textbf{0.530} \\
\bottomrule
\end{tabular}}
\vspace{-0.8em}
\caption{Offline \dataset{} performance. Foreground segmentation is used unless marked $^\dagger$.}
\label{tab:roboiad-detail}
\vspace{-1em}
\end{minipage}
\end{table*}

\section{Experiments}

\subsection{Experimental Setup}

\paragraph{Datasets.}
We evaluate on \dataset{} and four public multi-view IAD benchmarks.
MAD-Sim and MAD-Real~\citep{zhou2023pad} cover rendered and real multi-pose objects, RAD~\citep{zhou2024rad} contains robot-held real captures, and PIAD-Sim~\citep{yang2025piad} contains industrial objects.
All experiments are single-category; \dataset{} provides four normal training instances per category, whereas the other benchmarks provide one.

\paragraph{Compared methods.}
We compare against the pose-aware render-and-compare methods SplatPose~\citep{kruse2024splatpose} and SplatPose+~\citep{liu2024splatposeplus}, and the multi-view method PIAD~\citep{yang2025piad}.
We also include the pose-free 2D detectors PatchCore~\citep{roth2022patchcore} and UniNet~\citep{wei2025uninet}, and the reconstruction-based Dinomaly2~\citep{guo2025dinomaly2}, which supports multi-class, multi-view, and RGB--3D anomaly detection.
All results are from our own reproduction runs.
More recent pose-agnostic multi-view methods such as Wave-Pose3D~\citep{shao2026wavelet} and PiCo~\citep{yan2026pico} are not included because their code was unavailable when we ran the experiments.

\paragraph{Metrics.}
We report image- and pixel-level AUROC and AP.
On \dataset{}, we also report object-level AUROC and AP via each mode's readout.
Active inspection further reports acquired views and modeled acquisition time.

\paragraph{Implementation details.}
SplatPose, SplatPose+, and PIAD run in their default configurations.
To accommodate cross-instance variation, we choose multi-class 2D baselines.
On \dataset{}, foreground-isolated baselines also use SAM3, and Dinomaly2 uses \ourspsv{}'s segmentation and shared crop to isolate reference conditioning.
Our detector trains for 3000 AdamW steps per category.

\subsection{Results on Existing Public Benchmarks}

Table~\ref{tab:passive} reports the four public benchmarks.
MAD-Sim, RAD, and PIAD-Sim are captured without any scene background, so they probe pose-varying perception in isolation from clutter.
For localization, we report pixel AP rather than pixel AUROC.
Normal pixels outnumber defective ones by orders of magnitude, so pixel AUROC can saturate near one and lose discriminative power, whereas AP is governed by the rare positive pixels.
SplatPose+ and PIAD achieve the best scores on individual entries, including MAD-Sim pixel AP and image AUROC.
Across the four benchmarks, however, \ourspsv{} attains the highest macro average: 0.929 image AUROC and 0.478 pixel AP, versus 0.844/0.351 for the next-best SplatPose+.
It also achieves the best image AUROC on three of the four datasets.
On MAD-Sim and MAD-Real, where the pose-free 2D detectors score lower, pose-aligned reference conditioning yields 0.969 and 0.838 image AUROC.
The pose-free 2D detectors nevertheless obtain second-best entries on PIAD-Sim.
These results suggest that generic 2D features remain useful for multi-view data and motivate pairing a 2D reconstruction network with 3D modeling.
On the 14 real-world categories of PIAD-Real~\citep{yang2025piad}, \ourspsv{} further reaches 0.973 image AUROC, compared with 0.926 reported by PIAD.

\subsection{Results on \dataset{}: Offline}

Table~\ref{tab:roboiad-detail} reports the offline setting of \dataset{}, whose multiple test instances per category enable object-level scores.
On the raw cluttered frames the multi-view methods drop to near chance (SplatPose 0.521, SplatPose+ 0.506, and PIAD 0.544 image AUROC), so we also report their SAM3 foreground-isolated variants.
Foreground isolation increases image AUROC to 0.691 for SplatPose+ and 0.627 for PIAD.
Their object AUROC remains 0.527 and 0.562, respectively, compared with 0.899 for \ourspsv{}.
The pose-free 2D detectors achieve 0.754 object AUROC for PatchCore and 0.613 for UniNet.
Dinomaly2 attains the second-best results.
One possible explanation is that its multi-class representations and extension to multi-view inspection suit this setting.
The fine defects in \dataset{} may also favor image features that capture shading changes over geometry-centric comparisons.
Image-level labels mark only the views in which the defect is visible, so a single view answers whether that view shows a defect, not whether the object is defective.
We therefore emphasize object-level metrics for inspection decisions, since an object is judged from all its views.
For localization under extreme class imbalance, pixel AP is more informative than pixel AUROC.
On these metrics, \ourspsv{} reaches 0.899 object AUROC and 0.530 pixel AP, compared with the runner-up's 0.850 and 0.461.

\subsection{Results on \dataset{}: Online}

Table~\ref{tab:active} compares three acquisition strategies on all 40 categories and 1{,}192 test objects using the same frozen detector and executed robot poses.
\ourspsv{} processes the full 48-view menu with a top-3 mean readout.
The sparse-view variant applies set-cover selection and suspect refinement within that menu, whereas \oursact{} uses category-adaptive coverage followed by refinement at continuous off-menu poses.
Time is modeled from a common start pose using 0.1\,s per capture, 0.3\,s for the complete per-view inference pipeline, and arm motion at 2.0\,rad/s.
The one-time 126\,s-per-category offline calibration is excluded.
The inference allowance is based on the conditioned detector runtime on an RTX A6000: 86\,ms for one reference template and 285\,ms for all four templates when batched.
The 0.3\,s budget represents the complete per-view pipeline, including segmentation, registration, template rendering, and scoring.
\oursact{} achieves the highest object AUROC of 0.919 and pixel AP of 0.600 with 15.1 views, compared with 0.892 and 0.592 from 48 views for \ourspsv{} and 0.884 from 15.6 views for its sparse-view variant.
Accordingly, \oursact{} reduces the modeled online cost from \(48\times0.30+12.2=26.6\)\,s to \(15.1\times0.30+6.1+0.33\approx10.9\)\,s, where the final term amortizes calibration fallback, a \(2.44\times\) speedup with roughly one third of the views.

\begin{table}[t]
\centering
\small
\setlength{\tabcolsep}{2.5pt}
\begin{tabular}{@{}lcccc@{}}
\toprule
Method & Obj.\ AUROC & Pix.\ AP (top-1) & Views & Time (s) \\
\midrule
\ourspsv{} & 0.892 & 0.592 & 48.0 & 26.6 \\
\quad + sparse view & 0.884 & --- & 15.6 & --- \\
\oursact{} & \textbf{0.919} & \textbf{0.600} & \textbf{15.1} & \textbf{10.9} \\
\bottomrule
\end{tabular}
\vspace{-0.8em}
\caption{Comparison of acquisition strategies in the online setting of \dataset{} (macro over 40 categories).}
\label{tab:active}
\vspace{-0.5em}
\end{table}

\subsection{Ablation Study}

\paragraph{\ourspsv{}.}
The ``w/o reference conditioning'' variant removes the normal-reference input while retaining the matched reconstruction detector and preprocessing; it reduces object AUROC from 0.899 to 0.850 and pixel AP from 0.530 to 0.461 (Table~\ref{tab:ablation}).
The ``w/o pose estimation'' variant instead renders each reference at a random pose rather than the estimated query pose.
Its larger degradation to 0.637 object AUROC and 0.348 pixel AP shows that the detector relies on query--reference alignment and that the estimated poses are sufficiently accurate to establish it.
On MAD-Sim, replacing same-position fusion with global cross-attention drops image AUROC from 0.934 to 0.679, near the 0.675 no-reference baseline, while border corruption lifts pixel AP from 0.520 to 0.577.

\paragraph{\oursact{}.}
The ``w/o local refinement'' variant stops after coverage exploration, without acquiring suspect-centered views; object AUROC drops from 0.919 to 0.906 and pixel AP from 0.600 to 0.597. Defects are visible in 91.3\% of refinement views $\mathcal V_{\rm ref}$ versus 68.5\% of coverage views; on normal objects, the mean calibrated score $z_v$ drops from 4.43 at $v_{\rm sus}$ to 2.15 across $\mathcal V_{\rm ref}$, compared with 16.51 to 12.50 on defective objects, letting local verification reject single-view false positives.
The ``w/o pose-conditioned score calibration'' variant uses raw $s_v$ instead of $z_v$ for cross-view comparison and readout while retaining the remaining active pipeline, dropping object AUROC from 0.919 to 0.788 and pixel AP from 0.600 to 0.440.
Continuous off-menu viewpoints induce strong pose-dependent score shifts, making calibration essential for active exploration.

\begin{table}[t]
\centering
\small
\setlength{\tabcolsep}{2.5pt}
\begin{tabular}{lcc}
\toprule
Variant & Obj.\ AUROC & Pix.\ AP \\
\midrule
\ourspsv{} & 0.899 & 0.530 \\
\;\; w/o reference conditioning & 0.850 & 0.461 \\
\;\; w/o pose estimation & 0.637 & 0.348 \\
\midrule
\oursact{} & 0.919 & 0.600 \\
\;\; w/o local refinement & 0.906 & 0.597 \\
\;\; w/o pose-conditioned score calibration & 0.788 & 0.440 \\
\bottomrule
\end{tabular}
\vspace{-0.8em}
\caption{Ablation experiments of the principal components of \ourspsv{} and \oursact{} on \dataset{}.}
\label{tab:ablation}
\vspace{-1em}
\end{table}

\subsection{Qualitative Analysis}

\begin{figure}[t]
\centering
\includegraphics[width=\columnwidth]{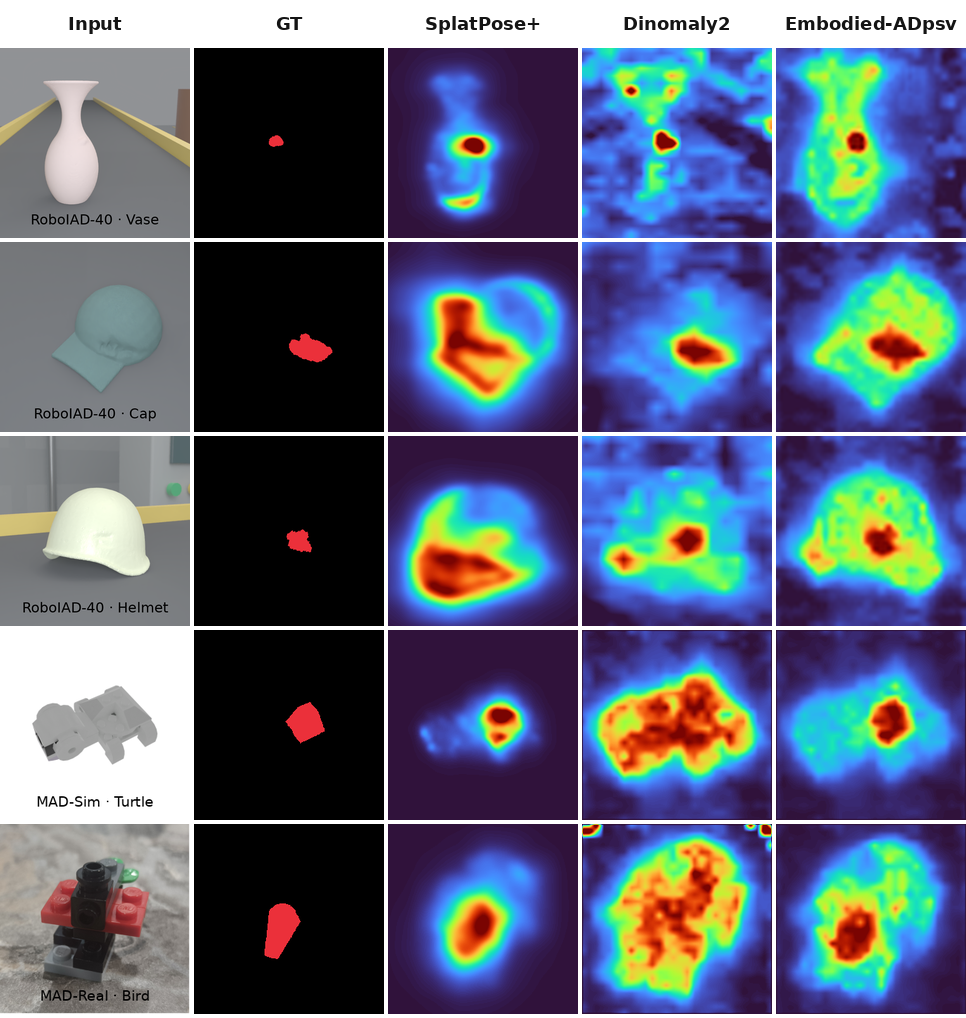}
\vspace{-0.8em}
\caption{Qualitative localization.
All methods use foreground segmentation and the same shared-box crop.}
\label{fig:qualitative}
\vspace{-1em}
\end{figure}

Figure~\ref{fig:qualitative} compares localization across three \dataset{} objects and two public
MAD examples.  SplatPose+ responds strongly to normal object regions in the cap and helmet cases,
where view-dependent rendering differences dominate its residual map.  Dinomaly2 likewise produces
broad object-level responses on several examples of MAD.  In contrast, pose-aligned reference conditioning
suppresses these normal variations, allowing \ourspsv{} to concentrate its response around the
annotated defect across different object geometries and acquisition domains.

\section{Conclusion and Limitations}

\dataset{} evaluates anomaly perception and robotic view acquisition together across 40 industrial categories with clutter, reachability constraints, and passive and online inspection. \ead{} pairs pose-aligned references for detection with pose-conditioned calibration for view selection. \ourspsv{} leads in average image AUROC and pixel AP across four public benchmarks. On \dataset{}, \oursact{} reaches 0.919 object AUROC with 15.1 views in 10.9 modeled seconds, versus 48 views and 26.6 seconds for passive inspection.

Closed-loop tests are limited to static simulation with fixed camera distance and lighting. Future work includes physical robot validation, dynamic multi-object conveyor tests, joint control of viewpoint, distance, and lighting, and vision--language--action integration.

\bibliography{references}

\clearpage
\appendix
\setcounter{secnumdepth}{1}
\setcounter{figure}{0}
\setcounter{table}{0}
\setcounter{algorithm}{0}
\renewcommand{\thefigure}{S\arabic{figure}}
\renewcommand{\thetable}{S\arabic{table}}
\renewcommand{\thealgorithm}{S\arabic{algorithm}}
\section*{Appendix}

\section{Dataset Scale Comparison}
\label{sec:supp-scale}

Table~\ref{tab:dataset-scale} compares \dataset{} with the four multi-view
benchmarks evaluated in the main paper.
\dataset{} is the largest on every axis: 40 categories (2$\times$ the next
largest), 1{,}352 object instances (13.5$\times$), and 64{,}896 images
(5.8$\times$).
The gap is largest on the instance axis, which is the one that matters for
evaluation: the compared benchmarks follow a same-instance protocol in which
each category contributes a single normal training object and one test object
per condition, so detection is evaluated on the very objects seen in training.
\dataset{} instead provides four normal training instances per category and
evaluates on 1{,}192 held-out physical instances (480 good and 712 defective),
making cross-instance generalization measurable.
It is also the only benchmark in the comparison that couples dense per-instance
coverage (48 collision-checked wrist-camera views per object) with robotic
acquisition constraints, so that view selection itself becomes part of the task.

\begin{table}[htb]
\centering
\small
\setlength{\tabcolsep}{4.5pt}
\resizebox{\columnwidth}{!}{%
\begin{tabular}{lcccc}
\toprule
Dataset & \#Cat. & \#Instances & \#Images & \#Views/inst. \\
\midrule
MAD-Sim~\citep{zhou2023pad} & 20 & 100 & 9{,}789 & $\sim$200 \\
MAD-Real~\citep{zhou2023pad} & 10 & 30 & 761 & $\sim$27 \\
RAD~\citep{zhou2024rad} & 13 & 18 & 5{,}848 & 68 \\
PIAD-Sim~\citep{yang2025piad} & 16 & 97 & 6{,}699 & 200 \\
PIAD-Real~\citep{yang2025piad} & 14 & 78 & 4{,}569 & $\sim$218 \\
\midrule
\dataset{} (ours) & \textbf{40} & \textbf{1{,}352} & \textbf{64{,}896} & 48 \\
\bottomrule
\end{tabular}
}
\caption{Comparison with the multi-view benchmarks evaluated in the main
paper. Instances count distinct physical objects; PIAD combines its CL and IL scenes.}
\label{tab:dataset-scale}
\end{table}

\FloatBarrier

\section{\dataset{} Categories and Defect Examples}
\label{sec:supp-examples}

\begin{figure*}[p]
\centering
\includegraphics[width=0.822\textwidth]{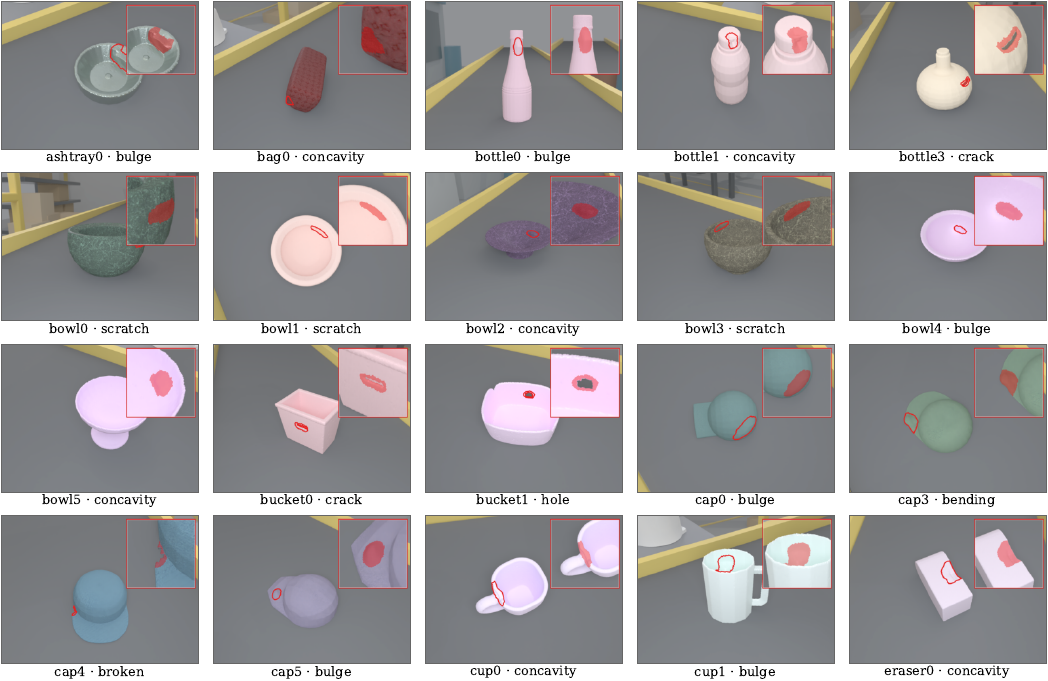}
\caption{Defective views from the first 20 \dataset{} categories in
alphabetical order.
In each tile, the red contour marks the ground-truth anomaly in the full image;
the upper-right inset shows a tighter crop with the mask overlaid in
translucent red.
Each view is selected independently of detector outputs as the view nearest the
75th percentile of visible ground-truth area for its category--defect pair.}
\label{fig:roboiad40-examples-a}

\vspace{0.1\baselineskip}
\includegraphics[width=0.822\textwidth]{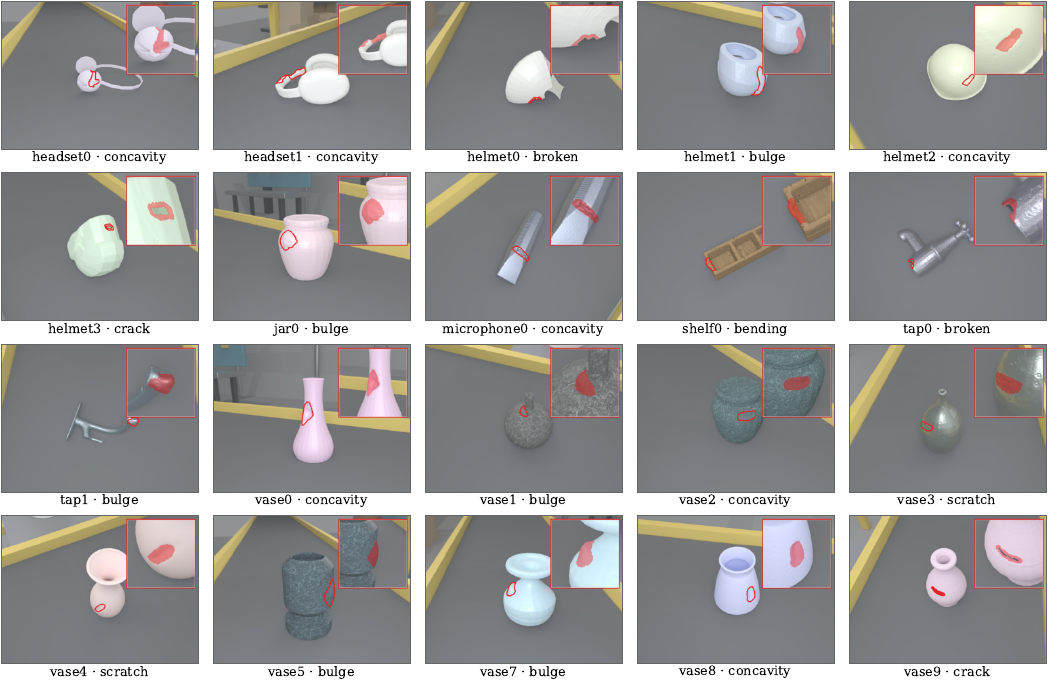}
\caption{Defective views from the remaining 20 \dataset{} categories in
alphabetical order.
The red contour marks the ground-truth anomaly in the full image, and the
upper-right inset shows a tighter crop with the mask overlaid in translucent
red.
Each view is selected independently of detector outputs as the view nearest the
75th percentile of visible ground-truth area for its category--defect pair.}
\label{fig:roboiad40-examples-b}
\end{figure*}

Figures~\ref{fig:roboiad40-examples-a} and~\ref{fig:roboiad40-examples-b}
provide one defective example from each of the 40 object categories.
The gallery complements the aggregate dataset statistics in the main paper by
showing variation in object geometry, material appearance, robotic viewpoint,
and defect scale.

Sample selection is independent of all detector outputs.
For each category, we deterministically rotate through its available defect
types and choose the view nearest the 75th percentile of visible ground-truth
area for the resulting category--defect pair.
This choice keeps small anomalies legible at page scale without limiting the
gallery to the largest, easiest views.

\section{Sparse-View Training and Unseen Viewpoints}
\label{sec:supp-unseen}

Embodied inspection moves the camera beyond any fixed training rig, so a
detector should remain reliable when training views cover only part of the
reachable viewing space.  We retrain each method on 12 of the 48 views per
category (farthest-point sampled) and evaluate the unchanged test set,
marking each frame \emph{seen} or \emph{unseen} by whether its nominal
viewpoint was used in training.  Since \dataset{} perturbs every pose, no
test pose ever exactly matches a training one; the split measures proximity
to trained viewpoints rather than exact repetition.

Table~\ref{tab:unseen-view} shows that \ourspsv{} degrades least on every
metric and leads unseen-view performance by a wide margin (e.g., pixel AP
$0.496$ versus $0.147$), while Dinomaly2 drops noticeably from seen to unseen.
Reconstruction-based SplatPose+ is not listed: under 12 views its hloc
triangulation fails or falls back to a degraded reconstruction on many
categories, leaving its detection near chance.  As \ourspsv{} scores each
query against pose-aligned normal references instead of memorized per-view
appearance, its accuracy hinges on pose estimation rather than viewpoint
familiarity, which suits embodied cameras that leave the trained viewpoints.

\begin{table}[htb]
\centering
\small
\setlength{\tabcolsep}{2.7pt}
\resizebox{\columnwidth}{!}{%
\begin{tabular}{lcccccc}
\toprule
& \multicolumn{2}{c}{Object AUROC} & \multicolumn{2}{c}{Image AUROC} & \multicolumn{2}{c}{Pixel AP} \\
\cmidrule(lr){2-3}\cmidrule(lr){4-5}\cmidrule(lr){6-7}
Method & seen & unseen & seen & unseen & seen & unseen \\
\midrule
Dinomaly2 & 0.823 & 0.746 & 0.730 & 0.705 & 0.216 & 0.147 \\
\ourspsv{} & \textbf{0.913} & \textbf{0.880} & \textbf{0.840} & \textbf{0.817} & \textbf{0.534} & \textbf{0.496} \\
\bottomrule
\end{tabular}}
\caption{Sparse-view experimentation on \dataset{}: each method is retrained on
12 of 48 views per category, and test frames are split by whether their
nominal viewpoint was trained (\emph{seen}) or not (\emph{unseen}).}
\label{tab:unseen-view}
\end{table}

\section{Per-Category Passive Results}
\label{sec:supp-per-class}

Tables~\ref{tab:roboiad40-per-class-object-auroc}--%
\ref{tab:roboiad40-per-class-pixel-ap} expand the main paper's passive
comparison to all 40 categories, reporting object AUROC, image AUROC, and pixel
AP, respectively.
For each test instance, the object score is the mean of its three highest valid
per-view scores; per-category object AUROC is then computed from these scores.
For image AUROC, a view is anomalous only when its occlusion-aware
ground-truth defect mask is nonempty.
Pixel AP is evaluated in the original full-image coordinates; anomaly maps
obtained after shared-box cropping are unwarped before evaluation.
Methods marked $^\dagger$ operate on the original cluttered frames without
foreground isolation, whereas unmarked variants use SAM3 foreground isolation.

Across all 40 categories (all 1{,}192 test instances under unified multi-view registration), \ourspsv{} attains the best macro result for all
three metrics: 0.899 object AUROC, 0.837 image AUROC, and 0.530 pixel AP.
For object AUROC, including ties, it ranks in the top two on 34 categories and
first on 20; for pixel AP, it ranks first on 29 categories and within the top two on all 40.
Although Dinomaly2 records comparable individual object-AUROC wins on simpler geometries, the higher macro
average and broader top-two coverage of \ourspsv{} show that its object-level
gain does not depend on a small set of categories.
The lowest \ourspsv{} object AUROC scores occur on tap1 (0.583), bowl0 (0.648), and vase1
(0.673), leaving clear room for category-specific improvement.

\begin{table*}[p]
\centering
\setlength{\tabcolsep}{2.5pt}
\renewcommand{\arraystretch}{0.88}
\begin{tabular}{lccccccccc}
\toprule
Category & \mbox{SplatPose$^\dagger$} & \mbox{SplatPose+$^\dagger$} & SplatPose+ & \mbox{PIAD$^\dagger$} & PIAD & PatchCore & UniNet & Dinomaly2 & EAD$_{\textsc{psv}}$ \\
\midrule
ashtray0 & 0.458 & 0.464 & 0.804 & 0.554 & 0.780 & \underline{0.851} & 0.696 & \textbf{1.000} & \textbf{1.000} \\
bag0 & 0.446 & 0.464 & 0.482 & 0.405 & 0.780 & 0.524 & 0.774 & \textbf{0.821} & \underline{0.792} \\
bottle0 & 0.661 & 0.601 & 0.309 & 0.684 & 0.548 & 0.881 & 0.571 & \textbf{0.911} & \underline{0.893} \\
bottle1 & 0.487 & 0.474 & 0.610 & 0.482 & 0.653 & 0.895 & 0.592 & \textbf{0.947} & \underline{0.939} \\
bottle3 & 0.500 & 0.337 & 0.583 & 0.599 & 0.508 & \underline{0.897} & 0.663 & 0.381 & \textbf{0.941} \\
bowl0 & 0.602 & 0.440 & 0.454 & 0.394 & 0.556 & \textbf{0.810} & \underline{0.732} & 0.667 & 0.648 \\
bowl1 & 0.449 & 0.639 & 0.518 & 0.384 & 0.671 & 0.366 & 0.602 & \underline{0.676} & \textbf{0.819} \\
bowl2 & 0.472 & 0.532 & 0.361 & 0.597 & 0.704 & 0.542 & 0.736 & \textbf{0.977} & \underline{0.963} \\
bowl3 & 0.440 & 0.551 & 0.491 & 0.546 & 0.495 & 0.718 & 0.491 & \underline{0.907} & \textbf{0.917} \\
bowl4 & 0.593 & 0.431 & 0.458 & 0.435 & 0.611 & \underline{0.870} & 0.509 & \textbf{1.000} & \textbf{1.000} \\
bowl5 & 0.443 & 0.557 & 0.382 & 0.307 & 0.351 & 0.903 & 0.553 & \underline{0.917} & \textbf{0.921} \\
bucket0 & 0.623 & 0.536 & 0.306 & 0.587 & 0.472 & 0.806 & 0.754 & \textbf{0.992} & \underline{0.980} \\
bucket1 & 0.639 & 0.536 & 0.595 & 0.349 & 0.663 & \underline{0.917} & 0.806 & \textbf{1.000} & \textbf{1.000} \\
cap0 & 0.491 & 0.551 & 0.699 & 0.556 & 0.759 & \underline{0.866} & 0.708 & 0.333 & \textbf{0.982} \\
cap3 & 0.623 & 0.439 & 0.610 & 0.579 & 0.645 & 0.452 & 0.447 & \underline{0.903} & \textbf{0.908} \\
cap4 & 0.474 & 0.465 & 0.482 & 0.443 & 0.425 & 0.684 & 0.478 & \textbf{0.969} & \underline{0.956} \\
cap5 & 0.408 & 0.303 & 0.338 & 0.623 & 0.636 & 0.649 & \underline{0.706} & \textbf{0.903} & \textbf{0.903} \\
cup0 & 0.589 & 0.482 & 0.595 & 0.423 & 0.607 & 0.863 & 0.583 & \underline{0.988} & \textbf{1.000} \\
cup1 & 0.684 & 0.464 & 0.321 & 0.548 & 0.637 & 0.714 & 0.595 & \textbf{0.946} & \underline{0.881} \\
eraser0 & 0.512 & 0.583 & 0.339 & 0.583 & 0.339 & \underline{0.988} & 0.941 & \textbf{1.000} & \textbf{1.000} \\
headset0 & 0.444 & 0.639 & 0.544 & 0.494 & 0.489 & 0.533 & 0.622 & \underline{0.911} & \textbf{0.983} \\
headset1 & 0.589 & 0.684 & 0.399 & 0.500 & 0.524 & 0.476 & 0.655 & \textbf{0.994} & \underline{0.988} \\
helmet0 & 0.417 & 0.696 & 0.569 & 0.333 & 0.475 & 0.609 & 0.554 & \textbf{0.946} & \underline{0.873} \\
helmet1 & 0.548 & 0.482 & 0.405 & 0.393 & 0.458 & 0.839 & 0.518 & \textbf{0.887} & \underline{0.851} \\
helmet2 & 0.500 & 0.583 & 0.370 & 0.623 & 0.587 & \underline{0.931} & 0.685 & 0.442 & \textbf{1.000} \\
helmet3 & 0.561 & 0.458 & \underline{0.811} & 0.617 & 0.655 & 0.682 & 0.629 & \textbf{0.822} & 0.799 \\
jar0 & 0.536 & 0.536 & 0.470 & 0.405 & 0.827 & \underline{0.911} & 0.536 & \textbf{0.917} & 0.893 \\
microphone0 & 0.316 & 0.548 & 0.827 & 0.631 & 0.488 & \textbf{0.923} & 0.821 & \underline{0.911} & 0.869 \\
shelf0 & 0.717 & 0.598 & 0.580 & \textbf{0.764} & 0.351 & 0.507 & 0.573 & 0.587 & \underline{0.736} \\
tap0 & 0.610 & 0.473 & \underline{0.750} & 0.568 & 0.576 & 0.708 & 0.383 & 0.629 & \textbf{0.917} \\
tap1 & 0.306 & 0.241 & \textbf{0.782} & 0.296 & 0.505 & 0.458 & 0.232 & \underline{0.667} & 0.583 \\
vase0 & 0.583 & 0.583 & 0.615 & 0.536 & 0.458 & 0.901 & 0.516 & \textbf{1.000} & \underline{0.964} \\
vase1 & 0.512 & 0.434 & 0.405 & 0.369 & 0.524 & \underline{0.720} & 0.506 & \textbf{0.768} & 0.673 \\
vase2 & 0.595 & 0.304 & 0.345 & 0.494 & 0.446 & 0.679 & 0.667 & \underline{0.726} & \textbf{0.756} \\
vase3 & 0.576 & 0.663 & 0.489 & 0.473 & 0.496 & 0.852 & 0.477 & \underline{0.890} & \textbf{0.958} \\
vase4 & 0.758 & 0.587 & 0.530 & 0.716 & 0.640 & 0.826 & 0.720 & \textbf{0.996} & \underline{0.981} \\
vase5 & 0.357 & 0.446 & 0.744 & 0.423 & 0.613 & 0.691 & 0.613 & \underline{0.804} & \textbf{0.816} \\
vase7 & 0.417 & 0.554 & 0.411 & 0.423 & 0.470 & 0.720 & 0.607 & \underline{0.875} & \textbf{0.893} \\
vase8 & 0.583 & 0.644 & 0.705 & 0.333 & 0.515 & \underline{0.992} & 0.792 & \textbf{1.000} & \textbf{1.000} \\
vase9 & 0.171 & 0.352 & 0.583 & 0.224 & 0.542 & \textbf{0.989} & 0.473 & \textbf{0.989} & \underline{0.981} \\
\midrule
\textbf{Macro average} & 0.517 & 0.509 & 0.527 & 0.492 & 0.562 & 0.754 & 0.613 & 0.850 & 0.899 \\
\bottomrule
\end{tabular}
\caption{Per-category object AUROC on all 40 \dataset{} categories.
Each object's score is the mean of its three highest valid per-view scores.
Bold and underlined entries denote the best and second-best result in each
category, respectively, with ties retained.
Methods marked $^\dagger$ use the original cluttered frames without foreground
isolation; unmarked variants use SAM3 foreground isolation.}
\label{tab:roboiad40-per-class-object-auroc}
\end{table*}

\begin{table*}[p]
\centering
\setlength{\tabcolsep}{2.5pt}
\renewcommand{\arraystretch}{0.88}
\begin{tabular}{lccccccccc}
\toprule
Category & \mbox{SplatPose$^\dagger$} & \mbox{SplatPose+$^\dagger$} & SplatPose+ & \mbox{PIAD$^\dagger$} & PIAD & PatchCore & UniNet & Dinomaly2 & EAD$_{\textsc{psv}}$ \\
\midrule
ashtray0 & 0.603 & 0.521 & 0.852 & 0.646 & 0.774 & 0.896 & 0.745 & \underline{0.934} & \textbf{0.944} \\
bag0 & 0.596 & 0.490 & 0.649 & 0.610 & 0.696 & 0.643 & 0.728 & \underline{0.811} & \textbf{0.813} \\
bottle0 & 0.643 & 0.490 & 0.718 & 0.650 & 0.428 & 0.789 & 0.512 & \underline{0.882} & \textbf{0.885} \\
bottle1 & 0.486 & 0.498 & 0.852 & 0.494 & 0.827 & 0.833 & 0.544 & \textbf{0.898} & \underline{0.897} \\
bottle3 & 0.553 & 0.514 & 0.688 & 0.634 & 0.405 & \underline{0.772} & 0.577 & 0.535 & \textbf{0.891} \\
bowl0 & 0.501 & 0.509 & 0.721 & 0.521 & 0.803 & 0.775 & 0.627 & \textbf{0.864} & \underline{0.853} \\
bowl1 & 0.470 & 0.522 & 0.533 & 0.476 & 0.586 & 0.600 & 0.472 & \underline{0.769} & \textbf{0.817} \\
bowl2 & 0.581 & 0.503 & 0.557 & 0.589 & 0.545 & 0.562 & 0.589 & \textbf{0.750} & \underline{0.748} \\
bowl3 & 0.552 & 0.508 & 0.573 & 0.522 & 0.637 & 0.536 & 0.487 & \underline{0.762} & \textbf{0.822} \\
bowl4 & 0.456 & 0.485 & 0.528 & 0.462 & 0.710 & 0.711 & 0.529 & \textbf{0.869} & \underline{0.861} \\
bowl5 & 0.478 & 0.509 & 0.563 & 0.492 & 0.462 & 0.704 & 0.471 & \textbf{0.827} & \underline{0.826} \\
bucket0 & 0.502 & 0.486 & 0.790 & 0.544 & 0.736 & 0.762 & 0.646 & \underline{0.860} & \textbf{0.889} \\
bucket1 & 0.595 & 0.517 & 0.760 & 0.610 & 0.764 & 0.719 & 0.687 & \textbf{0.891} & \underline{0.878} \\
cap0 & 0.643 & 0.515 & \underline{0.892} & 0.670 & 0.769 & 0.869 & 0.720 & 0.730 & \textbf{0.937} \\
cap3 & 0.549 & 0.514 & 0.501 & 0.542 & 0.599 & 0.670 & 0.647 & \textbf{0.834} & \underline{0.818} \\
cap4 & 0.419 & 0.524 & 0.523 & 0.448 & 0.572 & 0.707 & 0.640 & \underline{0.853} & \textbf{0.860} \\
cap5 & 0.518 & 0.484 & 0.646 & 0.499 & 0.568 & 0.640 & 0.669 & \textbf{0.810} & \underline{0.778} \\
cup0 & 0.573 & 0.523 & 0.754 & 0.595 & 0.703 & 0.760 & 0.636 & \underline{0.838} & \textbf{0.877} \\
cup1 & 0.569 & 0.526 & 0.685 & 0.664 & 0.595 & 0.647 & 0.586 & \textbf{0.803} & \underline{0.802} \\
eraser0 & 0.556 & 0.532 & 0.758 & 0.566 & 0.674 & 0.851 & 0.828 & \underline{0.958} & \textbf{0.965} \\
headset0 & 0.552 & 0.509 & \underline{0.853} & 0.619 & 0.502 & 0.572 & 0.584 & 0.805 & \textbf{0.892} \\
headset1 & 0.510 & 0.520 & 0.756 & 0.524 & 0.471 & 0.593 & 0.537 & \underline{0.835} & \textbf{0.854} \\
helmet0 & 0.497 & 0.467 & 0.799 & 0.473 & 0.447 & 0.655 & 0.595 & \textbf{0.846} & \underline{0.843} \\
helmet1 & 0.480 & 0.528 & \underline{0.725} & 0.487 & 0.630 & 0.633 & 0.614 & 0.718 & \textbf{0.757} \\
helmet2 & 0.525 & 0.501 & 0.591 & 0.557 & 0.570 & \underline{0.719} & 0.701 & 0.482 & \textbf{0.914} \\
helmet3 & 0.508 & 0.501 & \textbf{0.799} & 0.558 & 0.708 & 0.602 & 0.541 & 0.707 & \underline{0.734} \\
jar0 & 0.472 & 0.468 & 0.813 & 0.512 & 0.767 & 0.761 & 0.568 & \textbf{0.897} & \underline{0.875} \\
microphone0 & 0.624 & 0.507 & 0.818 & 0.667 & 0.756 & 0.787 & 0.730 & \underline{0.833} & \textbf{0.851} \\
shelf0 & \textbf{0.593} & 0.530 & 0.530 & 0.552 & 0.585 & 0.551 & 0.561 & 0.579 & \underline{0.591} \\
tap0 & 0.534 & 0.497 & \textbf{0.818} & 0.503 & 0.593 & 0.661 & 0.537 & 0.600 & \underline{0.797} \\
tap1 & 0.354 & 0.491 & \textbf{0.812} & 0.384 & 0.613 & 0.546 & 0.408 & 0.604 & \underline{0.626} \\
vase0 & 0.518 & 0.530 & 0.660 & 0.593 & 0.691 & 0.858 & 0.549 & \underline{0.907} & \textbf{0.912} \\
vase1 & 0.505 & 0.494 & 0.573 & 0.491 & 0.533 & 0.598 & 0.511 & \underline{0.733} & \textbf{0.746} \\
vase2 & 0.429 & 0.501 & 0.612 & 0.457 & 0.630 & 0.690 & 0.595 & \underline{0.784} & \textbf{0.799} \\
vase3 & 0.572 & 0.528 & 0.596 & 0.577 & 0.587 & 0.700 & 0.504 & \underline{0.740} & \textbf{0.789} \\
vase4 & 0.589 & 0.483 & 0.563 & 0.642 & 0.706 & 0.687 & 0.594 & \textbf{0.886} & \underline{0.879} \\
vase5 & 0.373 & 0.512 & 0.589 & 0.389 & 0.562 & \underline{0.621} & 0.578 & 0.612 & \textbf{0.724} \\
vase7 & 0.440 & 0.512 & 0.668 & 0.515 & 0.459 & 0.692 & 0.535 & \underline{0.855} & \textbf{0.858} \\
vase8 & 0.497 & 0.473 & 0.740 & 0.509 & 0.692 & 0.836 & 0.674 & \underline{0.934} & \textbf{0.940} \\
vase9 & 0.416 & 0.507 & 0.765 & 0.500 & 0.713 & 0.807 & 0.540 & \underline{0.917} & \textbf{0.918} \\
\midrule
\textbf{Macro average} & 0.521 & 0.506 & 0.691 & 0.544 & 0.627 & 0.700 & 0.595 & 0.794 & 0.837 \\
\bottomrule
\end{tabular}
\caption{Per-category image AUROC on all 40 \dataset{} categories.
Bold and underlined entries denote the best and second-best result in each
category, respectively, with ties retained.
Methods marked $^\dagger$ use the original cluttered frames without foreground
isolation; unmarked variants use SAM3 foreground isolation.}
\label{tab:roboiad40-per-class-image-auroc}
\end{table*}

\begin{table*}[p]
\centering
\setlength{\tabcolsep}{2.5pt}
\renewcommand{\arraystretch}{0.88}
\begin{tabular}{lccccccccc}
\toprule
Category & \mbox{SplatPose$^\dagger$} & \mbox{SplatPose+$^\dagger$} & SplatPose+ & \mbox{PIAD$^\dagger$} & PIAD & PatchCore & UniNet & Dinomaly2 & EAD$_{\textsc{psv}}$ \\
\midrule
ashtray0 & 0.068 & 0.018 & 0.363 & 0.114 & 0.332 & 0.422 & 0.267 & \underline{0.602} & \textbf{0.644} \\
bag0 & 0.007 & 0.002 & 0.012 & 0.015 & 0.033 & 0.076 & 0.125 & \underline{0.697} & \textbf{0.730} \\
bottle0 & 0.016 & 0.004 & 0.019 & 0.017 & 0.015 & 0.381 & 0.032 & \textbf{0.743} & \underline{0.738} \\
bottle1 & 0.013 & 0.004 & 0.080 & 0.017 & 0.170 & 0.399 & 0.044 & \underline{0.691} & \textbf{0.698} \\
bottle3 & 0.017 & 0.005 & 0.026 & 0.034 & 0.017 & \underline{0.203} & 0.100 & 0.186 & \textbf{0.658} \\
bowl0 & 0.015 & 0.004 & 0.060 & 0.017 & 0.107 & 0.231 & 0.089 & \underline{0.393} & \textbf{0.466} \\
bowl1 & 0.002 & 0.001 & 0.005 & 0.004 & 0.019 & 0.032 & 0.039 & \underline{0.260} & \textbf{0.400} \\
bowl2 & 0.005 & 0.002 & 0.020 & 0.006 & 0.013 & 0.027 & 0.015 & \underline{0.357} & \textbf{0.389} \\
bowl3 & 0.003 & 0.001 & 0.007 & 0.006 & 0.015 & 0.035 & 0.013 & \underline{0.196} & \textbf{0.432} \\
bowl4 & 0.005 & 0.002 & 0.008 & 0.018 & 0.178 & 0.116 & 0.067 & \textbf{0.562} & \underline{0.530} \\
bowl5 & 0.007 & 0.003 & 0.009 & 0.011 & 0.010 & 0.058 & 0.026 & \underline{0.198} & \textbf{0.215} \\
bucket0 & 0.021 & 0.004 & 0.141 & 0.022 & 0.057 & 0.344 & 0.257 & \underline{0.661} & \textbf{0.712} \\
bucket1 & 0.027 & 0.006 & 0.096 & 0.031 & 0.077 & 0.237 & 0.194 & \textbf{0.546} & \underline{0.524} \\
cap0 & 0.044 & 0.010 & 0.097 & 0.056 & 0.090 & 0.269 & 0.153 & \underline{0.445} & \textbf{0.638} \\
cap3 & 0.011 & 0.005 & 0.009 & 0.014 & 0.033 & 0.101 & 0.127 & \textbf{0.446} & \underline{0.431} \\
cap4 & 0.005 & 0.002 & 0.007 & 0.008 & 0.041 & 0.110 & 0.104 & \underline{0.447} & \textbf{0.475} \\
cap5 & 0.007 & 0.002 & 0.011 & 0.006 & 0.011 & 0.045 & 0.050 & \textbf{0.443} & \underline{0.347} \\
cup0 & 0.024 & 0.005 & 0.056 & 0.030 & 0.054 & 0.225 & 0.165 & \underline{0.528} & \textbf{0.605} \\
cup1 & 0.015 & 0.004 & 0.057 & 0.015 & 0.026 & 0.159 & 0.072 & \textbf{0.464} & \underline{0.427} \\
eraser0 & 0.023 & 0.006 & 0.052 & 0.031 & 0.051 & 0.490 & 0.462 & \underline{0.792} & \textbf{0.807} \\
headset0 & 0.012 & 0.002 & 0.020 & 0.035 & 0.023 & 0.061 & 0.090 & \underline{0.514} & \textbf{0.625} \\
headset1 & 0.009 & 0.002 & 0.037 & 0.020 & 0.017 & 0.099 & 0.102 & \underline{0.586} & \textbf{0.613} \\
helmet0 & 0.023 & 0.002 & 0.169 & 0.018 & 0.016 & 0.111 & 0.105 & \textbf{0.658} & \underline{0.625} \\
helmet1 & 0.021 & 0.004 & 0.044 & 0.029 & 0.050 & 0.129 & 0.099 & \underline{0.433} & \textbf{0.541} \\
helmet2 & 0.007 & 0.004 & 0.014 & 0.016 & 0.038 & 0.139 & \underline{0.180} & 0.011 & \textbf{0.497} \\
helmet3 & 0.013 & 0.003 & 0.108 & 0.017 & 0.047 & 0.085 & 0.081 & \underline{0.278} & \textbf{0.361} \\
jar0 & 0.014 & 0.004 & 0.128 & 0.027 & 0.139 & 0.408 & 0.113 & \textbf{0.693} & \underline{0.691} \\
microphone0 & 0.076 & 0.020 & 0.254 & 0.098 & 0.229 & 0.367 & 0.345 & \textbf{0.613} & \underline{0.569} \\
shelf0 & 0.011 & 0.002 & 0.023 & 0.012 & 0.033 & 0.038 & 0.042 & \underline{0.058} & \textbf{0.133} \\
tap0 & 0.018 & 0.005 & \underline{0.456} & 0.019 & 0.040 & 0.204 & 0.097 & 0.163 & \textbf{0.483} \\
tap1 & 0.007 & 0.001 & \textbf{0.303} & 0.011 & 0.029 & 0.041 & 0.033 & 0.186 & \underline{0.234} \\
vase0 & 0.025 & 0.008 & 0.026 & 0.063 & 0.100 & 0.387 & 0.062 & \underline{0.621} & \textbf{0.622} \\
vase1 & 0.003 & 0.001 & 0.005 & 0.004 & 0.009 & 0.051 & 0.013 & \textbf{0.315} & \underline{0.314} \\
vase2 & 0.005 & 0.002 & 0.013 & 0.005 & 0.024 & 0.163 & 0.036 & \underline{0.471} & \textbf{0.479} \\
vase3 & 0.020 & 0.010 & 0.027 & 0.025 & 0.064 & 0.150 & 0.052 & \underline{0.442} & \textbf{0.501} \\
vase4 & 0.005 & 0.001 & 0.009 & 0.016 & 0.055 & 0.203 & 0.022 & \underline{0.684} & \textbf{0.692} \\
vase5 & 0.005 & 0.002 & 0.015 & 0.006 & 0.021 & \underline{0.075} & 0.018 & 0.067 & \textbf{0.268} \\
vase7 & 0.003 & 0.001 & 0.021 & 0.005 & 0.004 & 0.139 & 0.025 & \underline{0.717} & \textbf{0.727} \\
vase8 & 0.011 & 0.002 & 0.039 & 0.010 & 0.048 & 0.254 & 0.049 & \underline{0.667} & \textbf{0.729} \\
vase9 & 0.008 & 0.002 & 0.034 & 0.018 & 0.086 & 0.150 & 0.058 & \underline{0.600} & \textbf{0.623} \\
\midrule
\textbf{Macro average} & 0.016 & 0.004 & 0.072 & 0.023 & 0.061 & 0.180 & 0.101 & 0.461 & 0.530 \\
\bottomrule
\end{tabular}
\caption{Per-category pixel AP on all 40 \dataset{} categories.
Pixel AP is evaluated in the original full-image coordinates; maps produced
after shared-box cropping are unwarped before evaluation.
Bold and underlined entries denote the best and second-best result in each
category, respectively, with ties retained.
Methods marked $^\dagger$ use the original cluttered frames without foreground
isolation; unmarked variants use SAM3 foreground isolation.}
\label{tab:roboiad40-per-class-pixel-ap}
\end{table*}

\section{Extended Cross-Dataset Qualitative Localization}
\label{sec:supp-qualitative}

\begin{figure*}[p]
    \centering
    \includegraphics[width=0.995\textwidth]{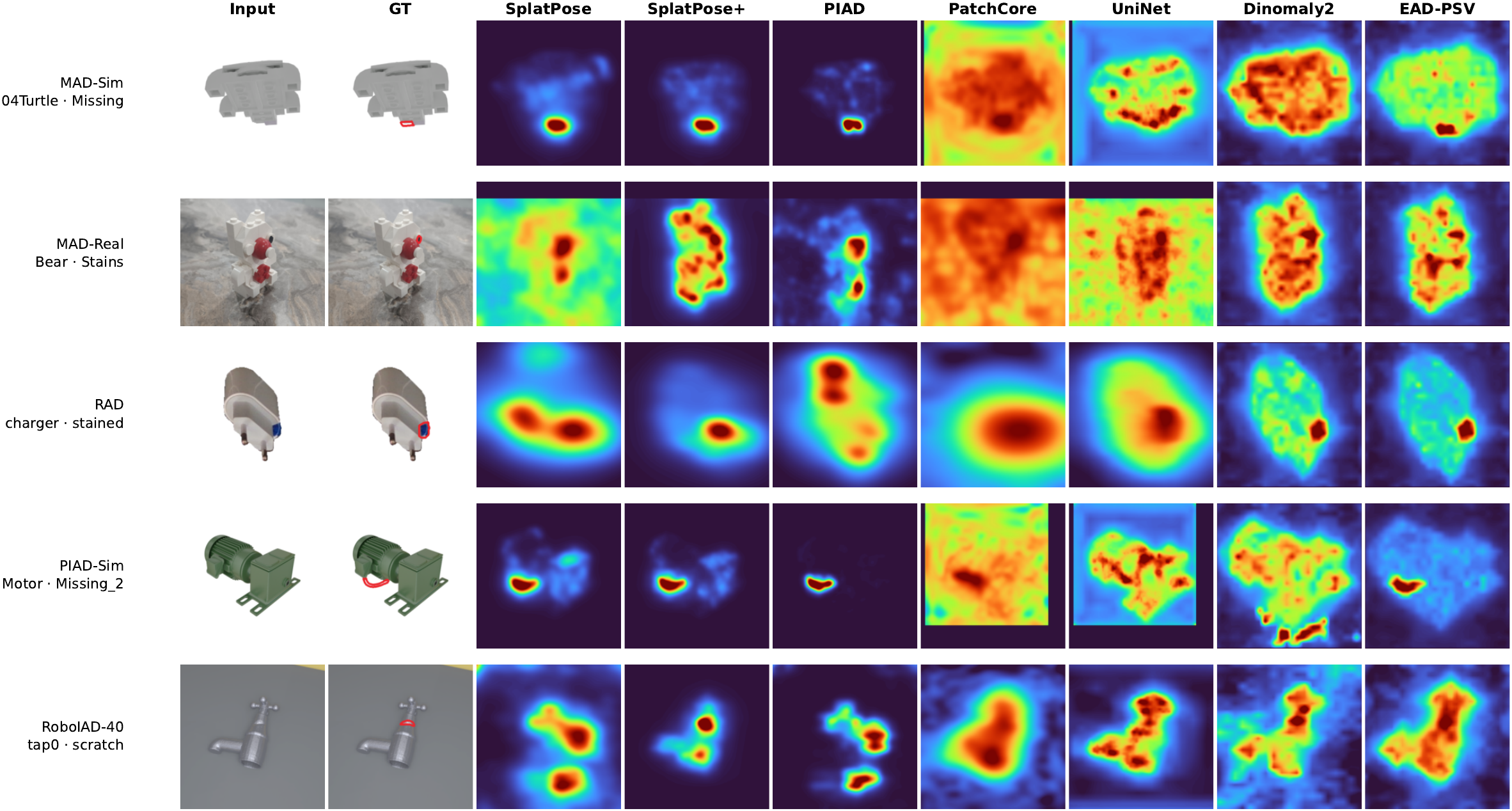}
    \caption{Extended localization on the first category set at near-median visible
    ground-truth area.
    For each benchmark, the selected defective view is nearest the
    within-category median among views available to SplatPose, SplatPose+, and
    PIAD.
    The red contour in the GT column marks the anomalous region.
    All predictions are displayed in the shared-box coordinate frame and
    independently normalized between their 2nd and 99.5th percentiles for
    visualization only.}
    \label{fig:supp-qualitative-median}

    \vspace{0.1\baselineskip}
    \includegraphics[width=0.995\textwidth]{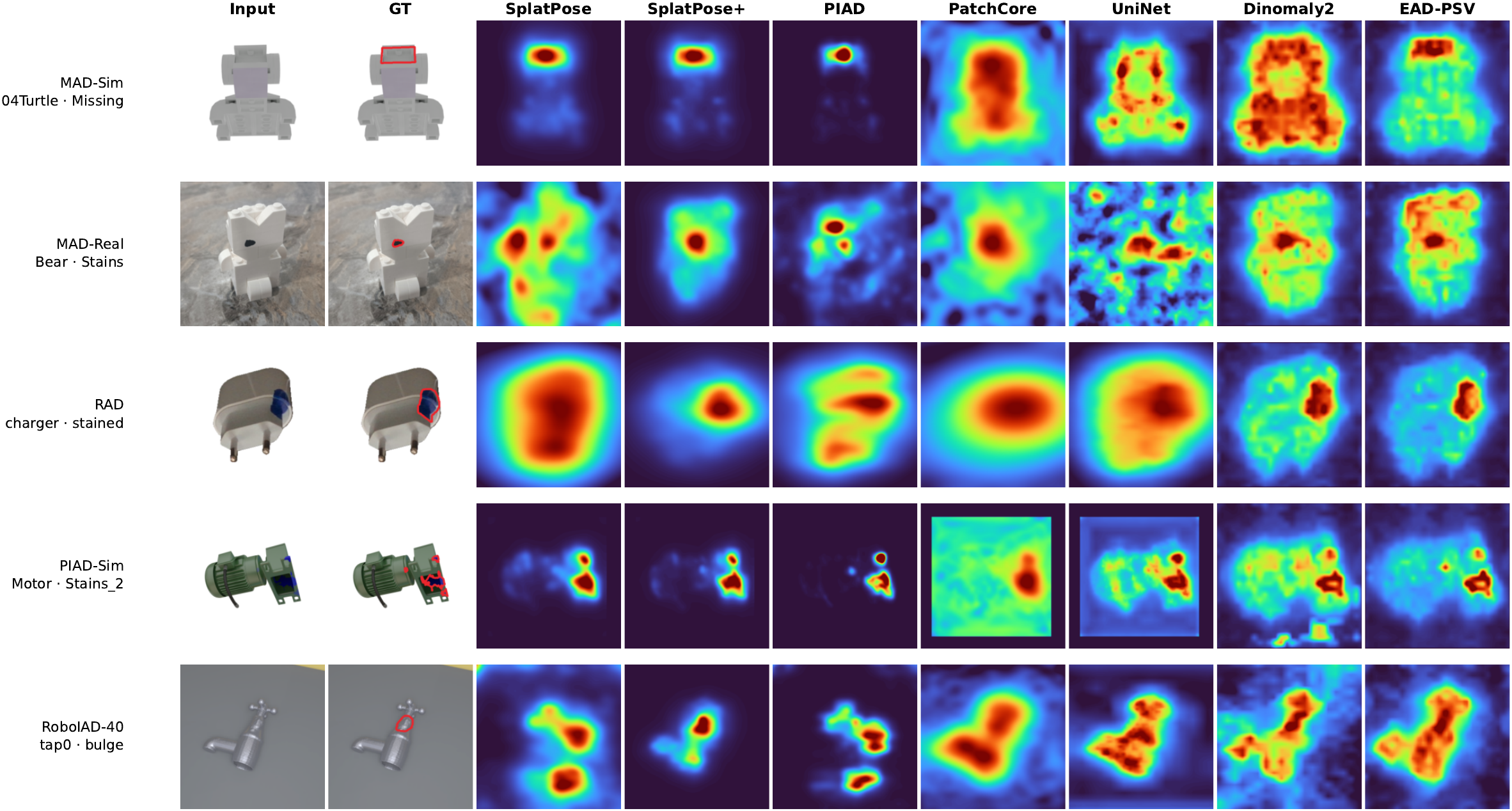}
    \caption{Extended localization on the first category set near the 85th
    percentile of visible ground-truth area.
    For each benchmark, the selected defective view is nearest the
    within-category 85th percentile among views available to SplatPose,
    SplatPose+, and PIAD.
    The red contour in the GT column marks the anomalous region.
    All predictions are displayed in the shared-box coordinate frame and
    independently normalized between their 2nd and 99.5th percentiles for
    visualization only.}
    \label{fig:supp-qualitative-large}
\end{figure*}

\begin{figure*}[p]
    \centering
    \includegraphics[width=0.995\textwidth]{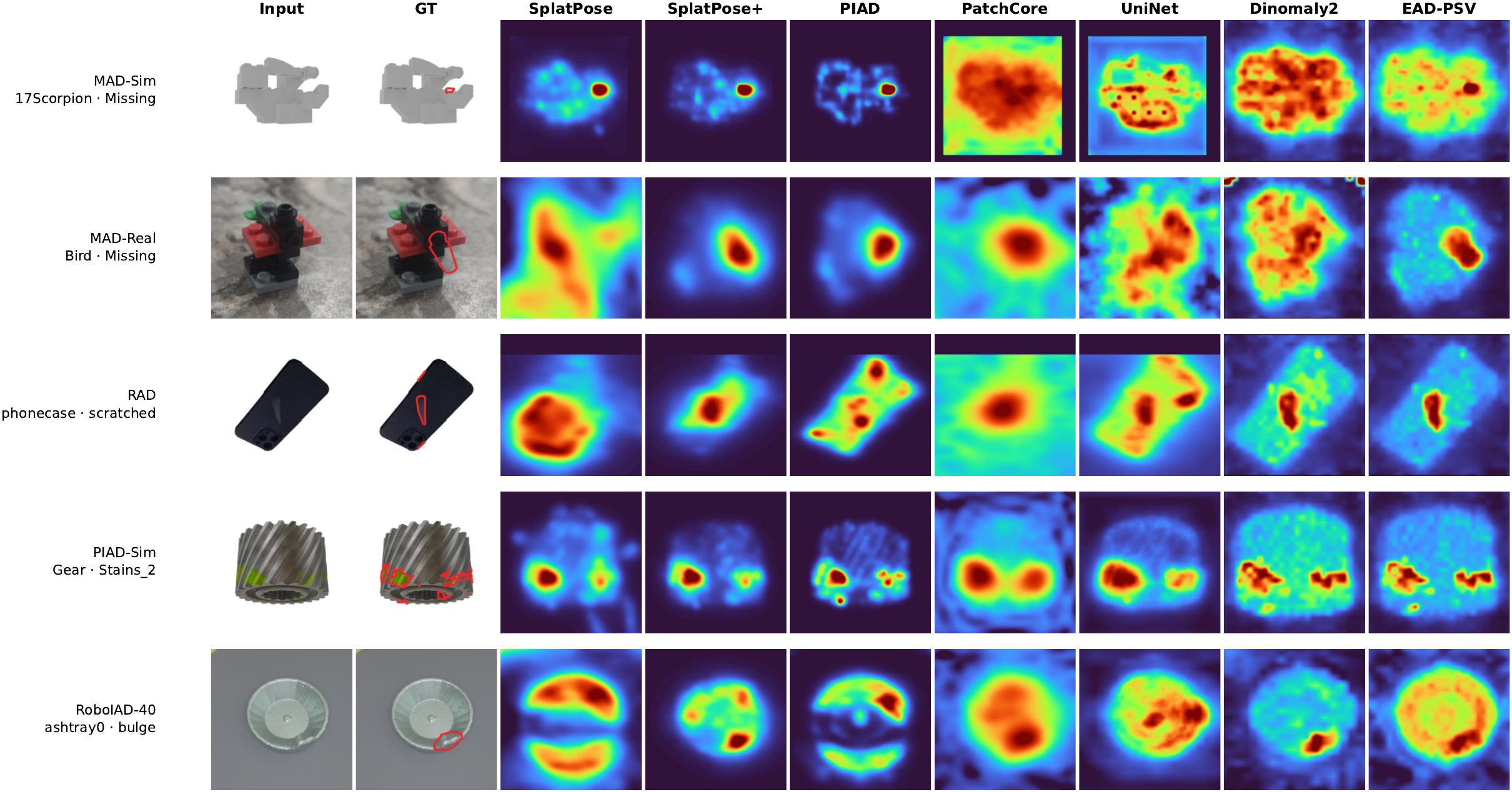}
    \caption{Extended localization on the second category set at near-median visible
    ground-truth area.
    For each benchmark, the selected defective view is nearest the
    within-category median among views available to SplatPose, SplatPose+, and
    PIAD.
    The red contour in the GT column marks the anomalous region.
    All predictions are displayed in the shared-box coordinate frame and
    independently normalized between their 2nd and 99.5th percentiles for
    visualization only.}
    \label{fig:supp-qualitative-median-b}

    \vspace{0.1\baselineskip}
    \includegraphics[width=0.995\textwidth]{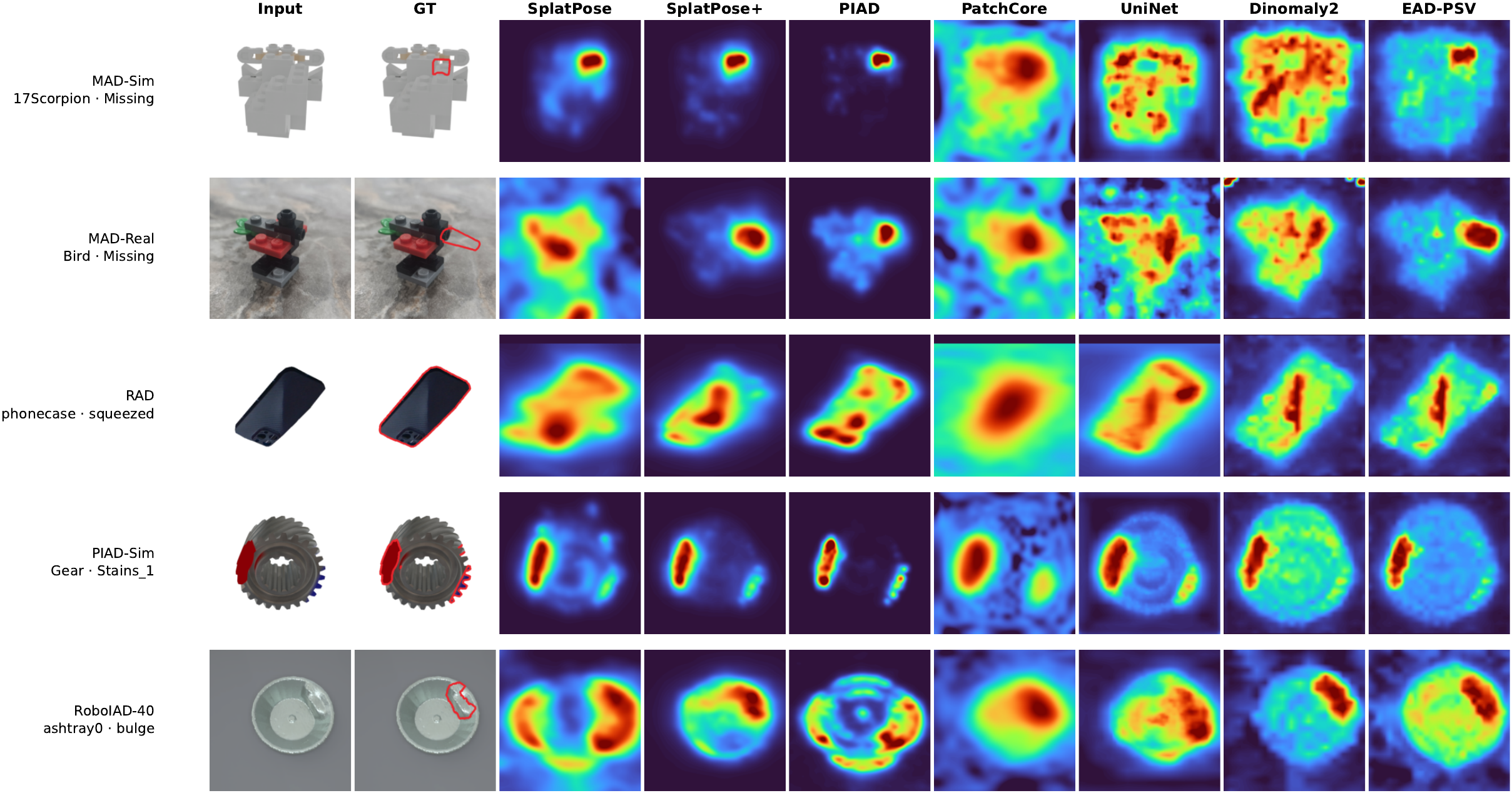}
    \caption{Extended localization on the second category set near the 85th
    percentile of visible ground-truth area.
    For each benchmark, the selected defective view is nearest the
    within-category 85th percentile among views available to SplatPose,
    SplatPose+, and PIAD.
    The red contour in the GT column marks the anomalous region.
    All predictions are displayed in the shared-box coordinate frame and
    independently normalized between their 2nd and 99.5th percentiles for
    visualization only.}
    \label{fig:supp-qualitative-large-b}
\end{figure*}

Figures~\ref{fig:supp-qualitative-median}--\ref{fig:supp-qualitative-large-b}
compare \ourspsv{} with six baselines on MAD-Sim, MAD-Real, RAD, PIAD-Sim, and
\dataset{}.
The comparison covers simulated and real captures, with two categories from
each benchmark.

For each benchmark, we predeclare two categories and retain defective views
available to all three geometry-based baselines: SplatPose, SplatPose+, and
PIAD.
Without inspecting predictions or detector scores, we select the views nearest
the 50th and 85th percentiles of visible full-frame ground-truth area within
each category.
Figures~\ref{fig:supp-qualitative-median} and
\ref{fig:supp-qualitative-large} show the first category set;
Figures~\ref{fig:supp-qualitative-median-b} and
\ref{fig:supp-qualitative-large-b} show the second.

The retained SplatPose, SplatPose+, and PIAD maps are projected into the exact
shared-box coordinate frame used by \ourspsv{}.
PatchCore and UniNet are rerun with the same configurations as the quantitative
comparison, while Dinomaly2 and \ourspsv{} use the frozen detector weights from
the main experiments.
For display only, each anomaly map is independently normalized between its
2nd and 99.5th percentiles; no visualization normalization enters evaluation.

SplatPose+ and PIAD produce compact responses in several examples, but they
also highlight normal object structure outside the red contour.
PatchCore, UniNet, and Dinomaly2 often spread high responses over broad object
regions.
\ourspsv{} frequently suppresses these diffuse activations and moves the peak
toward the annotated defect, particularly on the MAD-Sim, MAD-Real, and RAD
examples.
Its response remains diffuse on the \dataset{} ashtray examples, showing a
remaining failure case on this benchmark.

\section{Implementation and Reproducibility Details}
\label{sec:supp-implementation}

\subsection{Shared Detector}

Passive and active inspection use the same category-specific detector
checkpoint.  A query and its same-pose normal reference are foreground-isolated
and cropped by the same pixel rectangle before entering a shared frozen
DINOv2-reg encoder.  The eight tapped encoder blocks serve three roles.  Two
disjoint block groups form clean reconstruction targets, all eight query
features form the decoder source, and all eight reference features form the
position-aligned conditioning tokens.  Only the bottleneck, reference
projection, and decoder are optimized.

The conditional decoder preserves the full token sequence for self-attention
and its feed-forward layers, but applies reference conditioning only to the
784 patch tokens.  For patch position $k$, the query and reference features at
that same position are concatenated, projected by an MLP, gated by a learned
scalar, and added to the query token.  The class and register tokens bypass this
conditioning step.

\subsection{Objective and Inference Readout}

The implementation separates the scalar reconstruction objective from the
spatial residuals used to weight its gradient.  At each of two target scales,
the clean target and decoder output are flattened to
$768{\times}28{\times}28=602{,}112$ features per sample for a global cosine
distance.  Their mean is the reported training objective.  Separately, a
channel-wise cosine distance yields one value at each of the 784 spatial
locations.  The largest 10\% retain their full decoder gradient, while the
remaining locations receive a factor of 0.1.  Thus hard-location selection
changes the backward signal without replacing the global scalar objective.

At inference, the same spatial residuals are upsampled, averaged across the two
target scales, and smoothed.  Four same-pose template maps are fused by a
pixel-wise minimum.  The mean of the largest 1\% of pixels gives the view score,
and the mean of the three largest valid view scores gives the object score.
The fused map is unwarped to the original image before full-image pixel metrics
are computed.

\subsection{Normal References and Pose Input}

Each category has four independently optimized normal 3DGS templates.  Passive
inspection estimates the query pose from the pre-collected view bundle through
gallery retrieval, multi-view consistency, and differentiable refinement.
Active inspection instead receives the camera pose from the executed robot
state.  Both modes then render the same four templates and use the union of
their render boxes to crop the query and references in one common pixel frame.
Table~\ref{tab:supp-implementation-configuration} records the complete
frozen configuration.

\begin{table*}[p]
\centering
\scriptsize
\setlength{\tabcolsep}{4.5pt}
\renewcommand{\arraystretch}{1.08}
\begin{tabular}{
>{\raggedright\arraybackslash}p{0.17\textwidth}
>{\raggedright\arraybackslash}p{0.49\textwidth}
>{\raggedright\arraybackslash}p{0.27\textwidth}}
\toprule
Component & Construction & Tensor shape or fixed setting \\
\midrule
\multicolumn{3}{l}{\textit{Shared detector}} \\
Input and encoder &
One identical crop is applied to the query and same-pose reference; both pass
through the same frozen DINOv2-reg ViT-B/14 encoder. &
$392{\times}392$ input; $28{\times}28$ patch grid; code-indexed blocks 2--9;
each block outputs $B{\times}789{\times}768$, where
$789=1$ class $+4$ register $+784$ patch tokens. \\
Clean targets &
Average blocks 2--5 and 6--9 separately, remove the five special tokens, and
reshape the patch sequence. &
$E^1,E^2$: each $B{\times}768{\times}28{\times}28$. \\
Decoder source &
Training first corrupts the eight tapped query features with one shared
spatial mask and then averages them; inference averages the clean features.
Special tokens remain until decoding finishes. &
$B{\times}789{\times}768$; corruption probability $0.9$; square area
$20\%$--$50\%$; replaced values are sampled from border tokens. \\
Reference tokens &
Average all eight reference features, remove the five special tokens, and
apply a two-layer projection.  Training drops the entire reference with
probability $0.2$. &
$B{\times}784{\times}768$;
$768{\rightarrow}768{\rightarrow}768$. \\
Noisy bottleneck &
Two-stage trainable bottleneck applied to the decoder source. &
$768{\rightarrow}256{\rightarrow}3072{\rightarrow}768$; dropout $0.4$. \\
Conditional decoder &
Eight blocks, each containing 12-head linear self-attention, same-position
reference conditioning, and a feed-forward network.  Conditioning concatenates
$\mathrm{LN}(x_k)$ and $\mathrm{LN}(r_k)$ for each patch position and applies a
gated residual update; special tokens bypass this sublayer. &
Concatenation:
$B{\times}784{\times}1536$; conditioning MLP:
$1536{\rightarrow}3072{\rightarrow}768$; FFN:
$768{\rightarrow}3072{\rightarrow}768$; $\gamma_0=1.5$. \\
Decoder output &
Remove the five special tokens after the final decoder block and reshape the
remaining patches; the same output is compared with both clean targets. &
$D$: $B{\times}768{\times}28{\times}28$. \\
\midrule
\multicolumn{3}{l}{\textit{Training objective and inference readout}} \\
Scalar objective &
For $s\in\{1,2\}$, flatten $E^s$ and $D$ per sample, compute one global cosine
distance, average over the batch, and then average the two scales. &
$768{\times}28{\times}28=602{,}112$ features per sample;
$\mathcal{L}_{\mathrm{det}}=(\ell_1+\ell_2)/2$. \\
Hard-location weighting &
Compute channel-wise cosine residuals without gradient and rank all spatial
locations separately at each scale.  Register a hook on $D$ that preserves the
largest residuals and downweights the remainder. &
$R^s$: $B{\times}28{\times}28$; largest $10\%$: gradient
$\times1$; remaining $90\%$: gradient $\times0.1$. \\
Map and score readout &
Upsample and average the two residual maps, smooth them, fuse the four
same-pose template maps, and aggregate valid views. &
Bilinear $392{\times}392$; Gaussian $5{\times}5$, $\sigma=4$; pixel-wise
template minimum; top-$1\%$ view mean; mean of top three view scores per object. \\
\midrule
\multicolumn{3}{l}{\textit{Normal templates and pose input}} \\
Template bank &
Foreground-isolate four normal instances, initialize one point set per
instance, and optimize four independent 3DGS models. &
Silhouette-carved visual hull from foreground masks and calibrated training poses;
coarse/fine grids $64^3/128^3$, mask agreement at least $0.92$ among visible views,
with projection inside the image in at least $80\%$ of views;
at most 30,000 initialization points; no predicted depth or Umeyama alignment;
30,000 optimization steps; MCMC cap 35,000;
$0.8\mathcal{L}_1+0.2\mathcal{L}_{\mathrm{D\mbox{-}SSIM}}$. \\
Appearance model &
Penalize higher-order spherical-harmonic coefficients; use the artifact-audited
degree assigned to each category. &
SH regularization $0.03$; degree 1 for audited categories and degree 3
otherwise. \\
Passive pose &
Rank a 48-view template-0 gallery, run LoFTR on the top eight candidates,
estimate a circular-median orbit offset from trusted views, and refine three
pose seeds per query. &
Trusted at 15 matches; at least two trusted views; 150 Adam steps per seed;
select by $0.6\,\mathrm{IoU}+0.4\,\max(0,\mathrm{NCC})$. \\
Active pose and crop &
Use the camera pose from the executed robot state, bypassing passive
registration.  Both modes crop by the union of the four rendered template
boxes and unwarp the final map to the original frame. &
Square fill ratio $0.66$; identical rectangle for query and all references. \\
Optimization &
Train one detector per category on normal images only. &
3000 AdamW steps; learning rate $10^{-3}$; weight decay $10^{-4}$. \\
\bottomrule
\end{tabular}
\caption{Implementation configuration for \dataset{}.
Both modes share the template bank, detector weights, and per-view maps and raw scores. The passive object readout is shown in the table; active inspection uses pose-conditioned calibration and local median verification over the suspect neighborhood before object-level readout.}
\label{tab:supp-implementation-configuration}
\end{table*}

\subsection{Public-Benchmark Protocol Notes and Template Initialization}
\label{sec:hull-initialization-check}
\paragraph{Public-benchmark preprocessing.}
On RAD~\citep{zhou2024rad}, our PatchCore baseline resizes uncropped full frames to $224\times224$ and averages image AUROC across 18 instance directories (0.770), whereas the RAD paper reports 0.833 under center-cropped preprocessing (an alternative center-cropped reimplementation reaches 0.845). On MAD-Real~\citep{zhou2023pad}, all compared methods are evaluated on the eight categories with consistent foreground masks.

\paragraph{Template initialization comparison.}
Our public-benchmark experiments and released codebase initialize normal 3DGS templates by silhouette-carved visual hulls from foreground masks and calibrated training poses, requiring no monocular depth estimator. The full 40-category \dataset{} template bank was initially built with Depth Anything (DA3) point clouds prior to standardizing on visual hulls. To verify sensitivity to the point-cloud initializer, we rebuilt both initialization variants and retrained their detectors under identical settings (four templates per category, at most 30{,}000 initial points, 30{,}000 3DGS steps, MCMC cap 35{,}000, matched SH degrees, 3{,}000 detector steps, seed~0) on three categories covering all 26, 33, and 31 test instances, respectively. Table~\ref{tab:hull-initialization-check} shows virtually identical accuracy (hull vs.\ DA3: 0.890 vs.\ 0.886 object AUROC and 0.529 vs.\ 0.527 pixel AP). A broader nine-category end-to-end visual-hull check yields 0.898 object AUROC and 0.580 pixel AP across all test instances, confirming that downstream detection is insensitive to the choice of point-cloud initializer.

\begin{table}[t]
\centering\small
\begin{tabular}{llcc}
\toprule
Category & Init. & Object AUROC & Pixel AP \\
\midrule
bag0 & Hull & 0.7917 & 0.7204 \\
 & DA3 & 0.7976 & 0.7169 \\
bottle3 & Hull & 0.9563 & 0.6693 \\
 & DA3 & 0.9484 & 0.6697 \\
bowl5 & Hull & 0.9211 & 0.1965 \\
 & DA3 & 0.9123 & 0.1952 \\
\midrule
Macro & Hull & 0.8897 & 0.5287 \\
 & DA3 & 0.8861 & 0.5273 \\
\bottomrule
\end{tabular}
\caption{Matched template-initialization comparison on three \dataset{} categories across all test instances.}
\label{tab:hull-initialization-check}
\end{table}

\subsection{Greedy Surface Coverage and Leave-One-Template-Out Calibration}
\label{sec:supp-greedy-calib}
Algorithm~\ref{alg:greedy-cover} details the offline construction of the coverage tour prior $\mathcal{V}_{\mathrm{cover}}$ and the per-view normal calibration statistics $(\mu_v, \sigma_v)$ used by \oursact{}.
For each category, we sample 60 Fibonacci-dome candidate directions (elevation $8^\circ$--$82^\circ$) around the normal object center at the mean dome radius and retain the IK-reachable, collision-free subset $\mathcal{V}_{\mathrm{reach}}$.
Up to 4{,}000 Gaussian centers from the first normal template serve as surface anchors; an anchor is marked visible from $v\in\mathcal{V}_{\mathrm{reach}}$ if it projects inside the shared crop and passes a rendered-depth consistency test.
Greedy set cover adds views maximizing newly covered anchors until reaching coverage fraction $\rho=0.97$ of all reachable anchors.
For pose-conditioned calibration at any pose $v$ (either in $\mathcal{V}_{\mathrm{cover}}$ or a $\pm 12^\circ$ refinement offset), each of the $M=4$ normal templates is rendered at $v$ and scored in leave-one-template-out fashion using the remaining $M-1$ templates as references (pixel-wise minimum across the $M-1$ maps, followed by top-1\% mean); the empirical mean and standard deviation across the $M$ normal scores give $(\mu_v, \sigma_v)$, floored by $\sigma_0=0.005$ in $z_v=(s_v-\mu_v)/\max(\sigma_v,\sigma_0)$.

\begin{algorithm}[t]
\caption{Offline coverage prior and normal calibration}
\label{alg:greedy-cover}
\footnotesize
\begin{algorithmic}[1]
\REQUIRE Reachable candidates $\mathcal{V}_{\mathrm{reach}}$, normal templates $\mathcal{G}=\{G_1,\dots,G_M\}$, coverage target $\rho$, floor $\sigma_0$
\STATE Sample up to 4{,}000 Gaussian centers $\mathcal{P}$ from $G_1$
\FOR{$v \in \mathcal{V}_{\mathrm{reach}}$}
  \STATE $\operatorname{Vis}_v \leftarrow \{p \in \mathcal{P} \mid p \text{ passes crop and depth tests at } v\}$
\ENDFOR
\STATE $\mathcal{U} \leftarrow \bigcup_{v \in \mathcal{V}_{\mathrm{reach}}} \operatorname{Vis}_v$, \quad $\mathcal{C} \leftarrow \varnothing$, \quad $\mathcal{V}_{\mathrm{cover}} \leftarrow \varnothing$
\WHILE{$|\mathcal{C}| / |\mathcal{U}| < \rho$}
  \STATE $v^* \leftarrow \arg\max_{v \in \mathcal{V}_{\mathrm{reach}} \setminus \mathcal{V}_{\mathrm{cover}}} |\operatorname{Vis}_v \setminus \mathcal{C}|$
  \STATE $\mathcal{V}_{\mathrm{cover}} \leftarrow \mathcal{V}_{\mathrm{cover}} \cup \{v^*\}$, \quad $\mathcal{C} \leftarrow \mathcal{C} \cup \operatorname{Vis}_{v^*}$
\ENDWHILE
\FOR{each cached view $v$ in $\mathcal{V}_{\mathrm{cover}}$ and its $\pm 12^\circ$ refinement offsets}
  \FOR{$m = 1, \dots, M$}
    \STATE Score render of $G_m$ at pose $v$ against $\mathcal{G}\setminus\{G_m\}$ to obtain $s_{v,m}$
  \ENDFOR
  \STATE $\mu_v \leftarrow \operatorname{mean}_m(s_{v,m})$, \quad $\sigma_v \leftarrow \max(\operatorname{std}_m(s_{v,m}), \sigma_0)$
\ENDFOR
\RETURN $\mathcal{V}_{\mathrm{cover}}, \{(\mu_v, \sigma_v)\}$
\end{algorithmic}
\end{algorithm}

\section{Additional Evaluation}
\label{sec:supp-additional-eval}

\subsection{Real-World Evaluation on PIAD-Real}
\label{sec:supp-piad-real}
Table~\ref{tab:supp-piad-real} reports passive evaluation across all 14 real-world categories of PIAD-Real~\citep{yang2025piad} (10 CL and 4 IL categories), following the exact pose-free registration and visual-hull protocol used on PIAD-Sim.
\ourspsv{} achieves 0.973 image AUROC and 0.492 pixel AP, outperforming both the unconditional detector without reference conditioning (0.929 / 0.469) and the image AUROC reported by PIAD (0.926).
Substituting a mismatched-pose reference collapses accuracy to 0.521 image AUROC and 0.060 pixel AP, confirming that the detector actively relies on pose-aligned normal references on real photographs.
Because public benchmarks (MAD, RAD, and PIAD) do not group images into physically reachable per-instance acquisition bundles with enough distinct objects for cross-instance object-level evaluation, online active inspection is evaluated on \dataset{}.

\begin{table}[t]
\centering
\scriptsize
\setlength{\tabcolsep}{3.5pt}
\begin{tabular}{lcccc}
\toprule
Subset (Cat.) & Method & Img.\ AUROC & Pix.\ AP & Pix.\ AUROC \\
\midrule
\multirow{4}{*}{CL (10)}
 & PIAD (reported) & 0.915 & --- & 0.990 \\
 & w/o reference (plain) & 0.903 & 0.419 & 0.959 \\
 & Wrong-pose reference & 0.540 & 0.057 & --- \\
 & \ourspsv{} & \textbf{0.966} & \textbf{0.430} & 0.973 \\
\midrule
\multirow{4}{*}{IL (4)}
 & PIAD (reported) & 0.955 & --- & 0.991 \\
 & w/o reference (plain) & \textbf{0.993} & 0.593 & 0.986 \\
 & Wrong-pose reference & 0.472 & 0.066 & --- \\
 & \ourspsv{} & 0.990 & \textbf{0.649} & 0.989 \\
\midrule
\multirow{4}{*}{All (14)}
 & PIAD (reported) & 0.926 & --- & 0.991 \\
 & w/o reference (plain) & 0.929 & 0.469 & 0.966 \\
 & Wrong-pose reference & 0.521 & 0.060 & --- \\
 & \ourspsv{} & \textbf{0.973} & \textbf{0.492} & 0.978 \\
\bottomrule
\end{tabular}
\caption{Passive evaluation on the 14 real-world categories of PIAD-Real (macro averages).}
\label{tab:supp-piad-real}
\end{table}

\subsection{Detector Component Ablation on MAD-Sim}
\label{sec:supp-e2}
To isolate the contributions of same-position fusion, query-token corruption, and gating, we run matched single-factor ablations on three predeclared MAD-Sim categories (01Gorilla, 04Turtle, 11Pig) averaged over two matched random seeds (Table~\ref{tab:supp-e2}).
Three conclusions emerge.
First, \emph{same-position fusion carries the architectural gain}: replacing it with 12-head global cross-attention over reference tokens collapses performance to the unconditional plain baseline, yielding 0.679 versus 0.675 image AUROC and 0.171 versus 0.158 pixel AP, and leaves predictions nearly insensitive to mismatched poses, with a pixel AP drop of only 0.036.
Second, \emph{reference reliance is genuine rather than generic denoising}: every same-position variant collapses below the plain baseline under a wrong-pose reference, with the full model falling from 0.934 to 0.555 image AUROC and 0.577 to 0.022 pixel AP, and the uncorrupted variant dropping from 0.956 to 0.554 and 0.520 to 0.022.
Third, \emph{border-token corruption specifically sharpens localization}: compared with no corruption, it raises overall pixel AP from 0.520 to 0.577 and missing-part pixel AP from 0.589 to 0.655, outperforming zero replacement at 0.564.
A fixed open gate at $\gamma=1.5$ performs comparably to the learned gate, at 0.574 versus 0.577 pixel AP, indicating insensitivity to gate optimization.
Designing defect-tailored corruptions (e.g., irregular masks or localized feature perturbations) remains a worthwhile direction for future detector refinement.

\begin{table*}[t]
\centering
\scriptsize
\setlength{\tabcolsep}{5pt}
\begin{tabular}{lcccccc}
\toprule
\multirow{2}{*}{Variant (3 MAD-Sim cat., 2 seeds)} & \multicolumn{3}{c}{Aligned Reference (All Defects)} & \multicolumn{2}{c}{Wrong-Pose Ref.} & Missing \\
\cmidrule(lr){2-4}\cmidrule(lr){5-6}\cmidrule(lr){7-7}
 & Img.\ AUROC & Pix.\ AP & AUPRO & Img.\ AUROC & Pix.\ AP & Pix.\ AP \\
\midrule
Plain (no reference) & 0.675 & 0.158 & 0.829 & --- & --- & 0.217 \\
Global cross-attention + border & 0.679 & 0.171 & 0.826 & 0.592 & 0.135 & 0.244 \\
Same-position + no corruption & \textbf{0.956} & 0.520 & 0.961 & 0.554 & 0.022 & 0.589 \\
Same-position + zero corruption & 0.945 & 0.564 & \textbf{0.963} & 0.580 & 0.021 & 0.639 \\
Same-position + fixed gate ($\gamma{=}1.5$) & 0.936 & 0.574 & \textbf{0.963} & 0.569 & 0.022 & 0.646 \\
Full (same-position + border, learned gate) & 0.934 & \textbf{0.577} & \textbf{0.963} & 0.555 & 0.022 & \textbf{0.655} \\
\bottomrule
\end{tabular}
\caption{Single-factor detector component ablation on MAD-Sim (mean across 3 predeclared categories and 2 matched seeds). All same-position variants collapse under wrong-pose references, demonstrating genuine reference dependence.}
\label{tab:supp-e2}
\end{table*}

\subsection{Pose Perturbation Robustness and Mask Audit}
\label{sec:supp-pose-mask}
\paragraph{Pose perturbations.}
Because physical manipulators incur calibration and execution noise, we test sensitivity to 3D camera-pose errors in two settings across all 40 \dataset{} categories and 1{,}192 test objects (Table~\ref{tab:supp-pose}).
First, in a 12-view stress test (14{,}304 frames), uncorrected $3^\circ/10$\,mm and $10^\circ/40$\,mm 3D perturbations degrade object AUROC from 0.907 to 0.858 and 0.691 and inflate normal false-positive rate (FPR at the unperturbed operating threshold).
Per-view local render-and-compare refinement completely absorbs realistic $3^\circ/10$\,mm errors, recovering 0.918 versus 0.919 unperturbed object AUROC and 0.102 versus 0.090 normal FPR, while multi-hypothesis registration---refining the perturbed seed alongside retrieval candidates and selecting by silhouette IoU---absorbs $10^\circ/40$\,mm errors at 0.920 versus 0.919.
Second, in full closed-loop active inspection over $\sim$15.1 views per object, adding per-view local registration maintains 0.931 object AUROC and 0.606 top-1 pixel AP under $3^\circ/10$\,mm perturbations, matching 0.932 and 0.601 unperturbed, as local median verification filters single-view registration outliers while per-view refinement removes placement jitter.

\begin{table}[t]
\centering
\scriptsize
\setlength{\tabcolsep}{3.0pt}
\resizebox{\columnwidth}{!}{%
\begin{tabular}{llccc}
\toprule
Setting (40 cat., 1{,}192 obj.) & Correction & Obj.\ AUROC & Img.\ AUROC / Pix.\ AP & Obj.\ FPR \\
\midrule
\multicolumn{5}{l}{\textit{12-view stress test (Img.\ AUROC reported in col.\ 4)}} \\
$0^\circ / 0$\,mm & None & 0.907 & 0.828 & 0.083 \\
$0^\circ / 0$\,mm & Local reg. & 0.919 & 0.836 & 0.090 \\
$3^\circ / 10$\,mm & None & 0.858 & 0.795 & 0.488 \\
$3^\circ / 10$\,mm & Local reg. & 0.918 & 0.834 & 0.102 \\
$10^\circ / 40$\,mm & None & 0.691 & 0.655 & 0.969 \\
$10^\circ / 40$\,mm & Local reg. & 0.837 & 0.811 & 0.350 \\
$10^\circ / 40$\,mm & Multi-hyp.\ reg. & \textbf{0.920} & \textbf{0.838} & 0.138 \\
\midrule
\multicolumn{5}{l}{\textit{Closed-loop active inspection (top-1 Pix.\ AP reported in col.\ 4)}} \\
Executed FK poses & None (default) & 0.919 & 0.600 & --- \\
Executed FK poses & Local reg. & \textbf{0.932} & 0.601 & --- \\
FK $+ 3^\circ / 10$\,mm & Local reg. & 0.931 & \textbf{0.606} & --- \\
\bottomrule
\end{tabular}}
\caption{Robustness to 3D camera-pose perturbations across all 40 \dataset{} categories. Obj.\ FPR in the 12-view stress test is measured on normal objects at the fixed unperturbed operating threshold.}
\label{tab:supp-pose}
\end{table}

\paragraph{SAM3 mask quality audit.}
Audited against rasterized simulator object silhouettes across all 64{,}895 \dataset{} frames, SAM3 single-pass foreground masks achieve 0.984 mean IoU (0.991 median, 0.955 5th percentile), with only 0.59\% of frames below 0.90 IoU and 96.3\% of visible defect pixels preserved inside the foreground mask.
No manual correction is performed; automated filtering retains the highest-scoring instance within area bounds $[0.003, 0.75]$.
The baseline two-stage crop-zoom SAM3 variant achieves an equivalent 0.982 mean IoU across 59{,}135 paired frames, confirming that foreground quality is matched across methods.
Moreover, because visual-hull carving requires mask agreement across $\ge 92\%$ of views, isolated over-segmentation or dropped views have minimal impact on the normal template geometry.

\subsection{Matched Online Evaluation Protocol}
\label{sec:supp-matched-online}
Table~\ref{tab:supp-matched} compares 48-view passive, budget-matched passive set-cover (13.8 views), and continuous active \oursact{} (15.1 views) across identical object-level readouts and unified localization protocols on all 40 \dataset{} categories.
Under matched calibrated object readouts, \oursact{} with local median verification outperforms 48-view passive acquisition on both top-3 $z$-score aggregation, at 0.920 versus 0.898, and max-$z$ aggregation, at 0.919 versus 0.886, while using less than one third of the views; it also improves over explore-only acquisition without refinement at 0.919 versus 0.906 for max-$z$ and 0.920 versus 0.911 for top-3 $z$.
For localization across all 712 defective objects in unified shared-box coordinates, selecting each object's highest-calibrated view yields 0.600 pixel AP for \oursact{} versus 0.592 for 48-view passive acquisition.
Pooling all acquired views lowers active pixel AP to 0.439 versus 0.496 because coverage-exploration frames contain visible defects in 68.5\% of views compared with 91.3\% in refinement frames, diluting pooled precision with non-defective views; top-1 view selection naturally isolates the highest-evidence view, choosing a refinement view on 40.4\% of defective objects versus 29.6\% of normal objects.

\begin{table}[t]
\centering
\scriptsize
\setlength{\tabcolsep}{3.5pt}
\begin{tabular}{lccc}
\toprule
Protocol / Readout & Passive (48) & Set-Cover (13.8) & \oursact{} (15.1) \\
\midrule
\multicolumn{4}{l}{\textit{Object AUROC (1{,}192 test objects)}} \\
Top-3 raw (Eq.\ 6) & 0.892 & 0.903 & 0.855 \\
Top-3 calibrated $z$ & 0.898 & 0.904 & \textbf{0.920} \\
Max calibrated $z$ (Eq.\ 10) & 0.886 & 0.892 & \textbf{0.919} \\
Max raw & 0.870 & 0.885 & 0.788 \\
\midrule
\multicolumn{4}{l}{\textit{Pixel AP (712 defective objects, unified shared-box crop)}} \\
Top-1 view ($z$ / raw) & 0.592 / 0.575 & 0.595 & \textbf{0.600} \\
Top-3 views ($z$ / raw) & \textbf{0.586} / 0.582 & 0.579 & 0.577 \\
All acquired views (pooled) & 0.496 & \textbf{0.499} & 0.439 \\
GT-visible views (oracle) & 0.518 & 0.519 & \textbf{0.522} \\
\bottomrule
\end{tabular}
\caption{Matched-protocol comparison of passive and active acquisitions on \dataset{} (40-category macro averages).}
\label{tab:supp-matched}
\end{table}

\subsection{Sensitivity to Templates, Hyperparameters, and Reference Density}
\label{sec:supp-sensitivity}
\paragraph{Template count and sparse-view reference density.}
Table~\ref{tab:supp-template-views} (left) varies the number of normal training/reference instances $M \in \{1, 2, 4\}$ across all 40 \dataset{} categories (all test instances).
Moving from a single normal template ($M=1$) to multiple normal instances yields a $+0.10$ object AUROC and $+0.16$ pixel AP gain by covering cross-instance variation; $M=2$ already matches $M=4$ (0.905 vs.\ 0.899 object AUROC; 0.534 vs.\ 0.530 pixel AP) while halving per-view template rendering and decoding cost.
Table~\ref{tab:supp-template-views} (right) evaluates held-out 3DGS rendering quality on three \dataset{} categories (cap0, bottle3, bag0) as the number of calibrated training views varies from $N=5$ (matching the 5-view layout of fixed-rig benchmarks such as Real-IAD and MANTA) to $N=40$.
Five fixed views produce severe novel-view degradation ($-6.3$\,dB PSNR, silhouette IoU $0.863$ vs.\ $0.973$), whereas $N\ge 10$ calibrated views saturate reconstruction quality, clarifying why per-object 3DGS references require denser calibrated captures than 5-view unposed datasets.

\begin{table}[t]
\centering
\scriptsize
\setlength{\tabcolsep}{2.6pt}
\begin{tabular}{cccc@{\quad}ccccc}
\toprule
\multicolumn{4}{c}{Template Count (40 cat.)} & \multicolumn{5}{c}{3DGS Views (3 cat.)} \\
\cmidrule(lr){1-4}\cmidrule(lr){5-9}
$M$ & Obj. & Img. & Pix.\ AP & $N$ & PSNR & SSIM & IoU & DINO \\
\midrule
1 & 0.800 & 0.770 & 0.368 & 5 & 26.82 & 0.928 & 0.863 & 0.499 \\
2 & \textbf{0.905} & \textbf{0.838} & \textbf{0.534} & 10 & 32.68 & 0.964 & 0.963 & 0.606 \\
4 & 0.899 & 0.837 & 0.530 & 20 & 33.48 & 0.970 & 0.970 & \textbf{0.621} \\
 & & & & 30 & \textbf{34.03} & \textbf{0.971} & 0.954 & 0.620 \\
 & & & & 40 & 33.12 & 0.967 & \textbf{0.973} & 0.603 \\
\bottomrule
\end{tabular}
\caption{Left: sensitivity to normal template count $M$ on all 40 \dataset{} categories (AUROC for Obj./Img.). Right: held-out 3DGS reference quality versus training view count $N$ on three \dataset{} categories (PSNR in dB, silhouette IoU, and foreground DINO cosine similarity).}
\label{tab:supp-template-views}
\end{table}

\paragraph{Readout, coverage target $\rho$, and calibration floor $\sigma_0$.}
In Eq.~(6), the top-1\% pixel mean follows our single-view readout convention, while top-3 view averaging and coverage target $\rho=0.97$ were chosen on five and eight development categories, respectively, and then fixed across all 40 categories.
A 40-category sweep over cached maps shows stable passive object AUROC (0.886--0.919) for pixel fractions $p\in[0.1\%, 1\%]$ and $k\in[2, 48]$ views; larger pixel fractions ($p\ge 2\%$) dilute sub-percent defects and single-view max ($k=1$, 0.870) increases variance.
Table~\ref{tab:supp-hparams} (left) sweeps $\rho \in [0.80, 1.00]$ on the 48-view menu: $\rho$ smoothly controls the view budget (3.4 to 38.1 views), while calibrated object AUROC remains nearly flat (0.888--0.895).
Table~\ref{tab:supp-hparams} (right) sweeps the calibration standard-deviation floor $\sigma_0$ across active episodes: verified readout accuracy is highly stable for $\sigma_0\in[0.005, 0.01]$ ($\Delta\le 0.002$) and degrades gracefully at larger floors ($4\times$--$8\times$) as $z_v$ approaches uncalibrated raw scores, outperforming explore-only at every setting.

\begin{table}[t]
\centering
\scriptsize
\setlength{\tabcolsep}{2.8pt}
\begin{tabular}{cccc@{\quad}ccc}
\toprule
\multicolumn{4}{c}{Coverage Target (48-view menu)} & \multicolumn{3}{c}{Calibration Floor (active)} \\
\cmidrule(lr){1-4}\cmidrule(lr){5-7}
$\rho$ & Views & Top-3 raw & Max-$z$ & $\sigma_0$ & Verified $z$ & Explore $z$ \\
\midrule
0.80 & 3.4 & 0.887 & 0.888 & 0.0050 & \textbf{0.919} & \textbf{0.906} \\
0.85 & 4.2 & 0.892 & 0.891 & 0.0075 & 0.917 & 0.904 \\
0.90 & 6.1 & 0.889 & 0.893 & 0.0100 & 0.918 & 0.902 \\
0.93 & 8.0 & 0.896 & \textbf{0.895} & 0.0200 & 0.911 & 0.898 \\
0.95 & 10.1 & 0.894 & 0.890 & 0.0400 & 0.901 & 0.885 \\
0.97 & 13.8 & \textbf{0.903} & 0.892 & & & \\
0.99 & 22.6 & 0.895 & 0.891 & & & \\
1.00 & 38.1 & 0.893 & 0.892 & & & \\
\bottomrule
\end{tabular}
\caption{Hyperparameter sensitivity on all 40 \dataset{} categories (object AUROC). Left: coverage target $\rho$ on the 48-view menu. Right: calibration standard-deviation floor $\sigma_0$ in active episodes.}
\label{tab:supp-hparams}
\end{table}

\subsection{Defects Not Observable from the View Menu}
\label{sec:supp-unobservable}

\begin{figure}[t]
\centering
\includegraphics[width=\columnwidth]{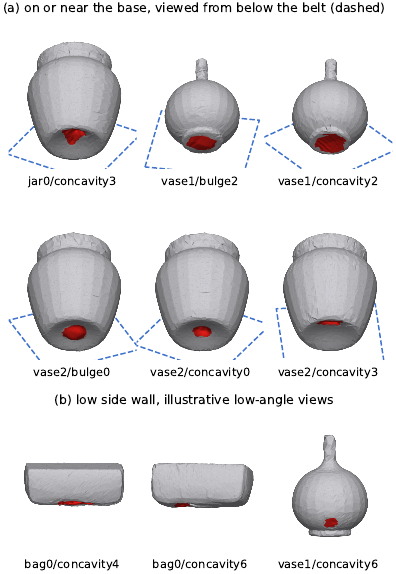}
\caption{The nine defects (red) with empty ground-truth masks in all 48 menu
views. (a) Defects on or near the base, viewed from below the belt plane
(dashed, schematic). (b) Defects low on the side wall, shown in illustrative
low-angle views.}
\label{fig:unobservable}
\end{figure}

Ground-truth masks are occlusion-aware.
For 9 of the 712 defective test instances, the mask is empty in all 48 menu
views (Figure~\ref{fig:unobservable}).
A ray test from sampled defect-surface points to each camera, with the object
as the only occluder, finds zero or trace exposure in these views.
Six defects lie on or near the base resting on the belt; from any sampled
direction above the belt, at most 1.3\% of the defect surface is exposed.
The other three lie low on the side wall; more than 2\% of the defect surface
is exposed only at elevations of 40$^\circ$ or below and only for some
azimuths, and none of the menu views falls in those directions.
All reported object-level results keep these instances labeled defective;
at image level their views count as normal, since none of them shows the defect.
Observing them would require a richer action space: lower or additional
viewpoints for the side-wall cases, and grasping to lift or reorient the
object for the base cases, which we leave to future work.

\end{document}